\documentclass[10pt,twocolumn,letterpaper]{article}

\PassOptionsToPackage{table,dvipsnames}{xcolor} %
\usepackage[pagenumbers]{wacv} %
\usepackage[accsupp]{axessibility}  %
\makeatletter
\@namedef{ver@subcaption.sty}{}
\makeatother

\usepackage{multirow}
\usepackage{bigdelim}   %
\usepackage{tabularx}

\usepackage{float}

\usepackage[table]{xcolor}
\definecolor{ourrow}{RGB}{245,245,245}
\definecolor{oursorange}{RGB}{255,171,79}
\definecolor{oursblue}{RGB}{214,234,248}
\definecolor{figaorange}{RGB}{255,127,17}
\definecolor{figacoral}{RGB}{238,82,83}
\definecolor{figayellow}{RGB}{196,135,0}
\definecolor{figbgreen}{RGB}{0,166,81}
\definecolor{figbblue}{RGB}{35,95,220}
\definecolor{xcatcorrect}{RGB}{46,125,50}
\definecolor{xcatsame}{RGB}{200,130,0}
\definecolor{xcatcross}{RGB}{198,40,40}

\definecolor{overalllow}{RGB}{244,157,146}
\definecolor{overallhigh}{RGB}{126,205,137}

\usepackage{booktabs}
\definecolor{wacvblue}{rgb}{0.21,0.49,0.74}
\usepackage[breaklinks,colorlinks,allcolors=wacvblue]{hyperref}

\def\wacvPaperID{11} %
\def\confName{WACV}
\def\confYear{2027}

\title{AnyReID: Unlock Powerful Representations with Foundation Model Adaptation for Generalizable Re-Identification on Unseen Categories}

\author{Dmytro Klepachevskyi$^{1,\dagger}$ \quad Markiian Leshchyshyn$^1$ \quad Alexander Wong$^{1}$ \\
Ashkan Ebadi$^2$ \quad Sirisha Rambhatla$^1$ \quad Yuhao Chen$^{1,\ddagger}$ \\[4pt]
$^1$University of Waterloo, Waterloo, ON, Canada \\
$^2$National Research Council Canada, Ottawa, ON, Canada \\
$^\dagger${\tt\small dklepach@uwaterloo.ca} \quad $^\ddagger${\tt\small yuhao.chen1@uwaterloo.ca}
}

\begin{document}
\newcommand{\ieeecopyrightnotice}{\copyright~2027 IEEE. Personal use of this material is permitted. Permission from IEEE must be obtained for all other uses, in any current or future media, including reprinting/republishing this material for advertising or promotional purposes, creating new collective works, for resale or redistribution to servers or lists, or reuse of any copyrighted component of this work in other works.}
\AddToHookNext{shipout/foreground}{%
  \put(\dimexpr 0.5\paperwidth\relax,\dimexpr -\paperheight + 0.30in\relax){%
    \makebox[0pt][c]{\parbox{\textwidth}{\centering\scriptsize\ieeecopyrightnotice}}}}

\maketitle
\begin{abstract}
Object re-identification (ReID) aims to retrieve images of the same instance across changes in
viewpoint, illumination, background, and acquisition conditions. Most existing ReID pipelines are
specialized to a narrow domain, such as persons, pets, or products, and therefore do not directly
answer a more general question: can one model re-identify arbitrary object instances from categories
that were never seen during training? We study this problem as \emph{generalizable object ReID}, or
\emph{Re-identify Anything}. To evaluate it, we build a benchmark of nine datasets spanning
everyday objects, pet faces, e-commerce products, and wildlife. Four object datasets -- CUTE,
PetFace, ShopID10K and WildlifeReID-10k -- are split by category into training, validation and test
sets, and two further galleries, GZGC and LeopardID2022, are held out entirely for testing to
probe out-of-distribution generalization. Training, validation and testing are separated to prevent
leakage, the splits share no category, identity or image, and the two wildlife galleries are never
used for training, validation or tuning. Retrieval is \emph{category-agnostic}, every query ranks
the entire test split with no category label given at inference. Under this protocol we compare frozen foundation-model descriptors with
metric-learning adaptation and retrieval-time reranking. Our strongest system adapts a frozen
DINOv3-L with LoRA and Circle Loss on the seen training categories and applies Recursive
Reciprocal-Expansion reranking at test time, with every hyperparameter selected on the
class-disjoint validation split. Across the nine test sets it improves the overall result
from 36.8 mAP / 66.8 Top-1 for the same backbone frozen, and 37.2 mAP for the best frozen model of
any scale, to 44.6 mAP / 73.6 Top-1, demonstrating that broad object ReID benefits from both
foundation-model representations and explicit instance-level metric transfer.
\end{abstract}

\begin{figure}[t]
  \centering
  \includegraphics[width=\linewidth]{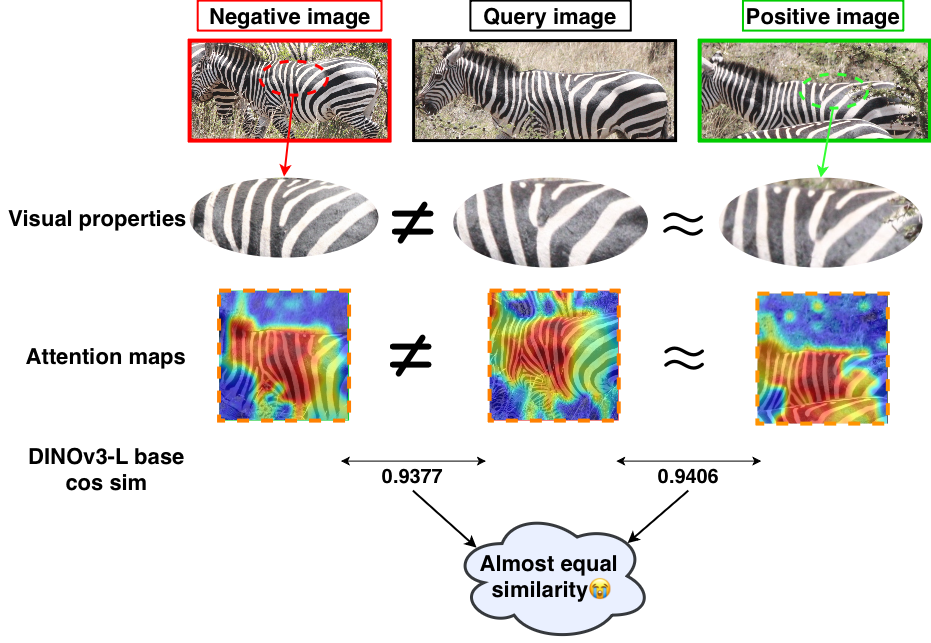}
  \caption{%
    \textbf{Why instance-level retrieval is hard for a general encoder.} Two plain zebras and a
    query. The \textcolor{figaorange}{\textbf{stripe pattern}} that identifies the individual is
    shared by the \textcolor{figacoral}{\textbf{negative}} as much as by the
    \textcolor{figbgreen}{\textbf{positive}}, and the
    \textcolor{figaorange}{\textbf{attention}} of a frozen DINOv3 ViT-L/16 covers the same body
    region in all three images. The resulting
    \textcolor{figaorange}{\textbf{cosine similarities}} are almost identical,
    \textcolor{figacoral}{\textbf{0.9377}} for the wrong match against
    \textcolor{figbgreen}{\textbf{0.9406}} for the right one.
  }
  \label{fig:reidentify-anything}
\end{figure}

\begin{figure*}[t]
  \centering
  \includegraphics[width=0.9\linewidth]{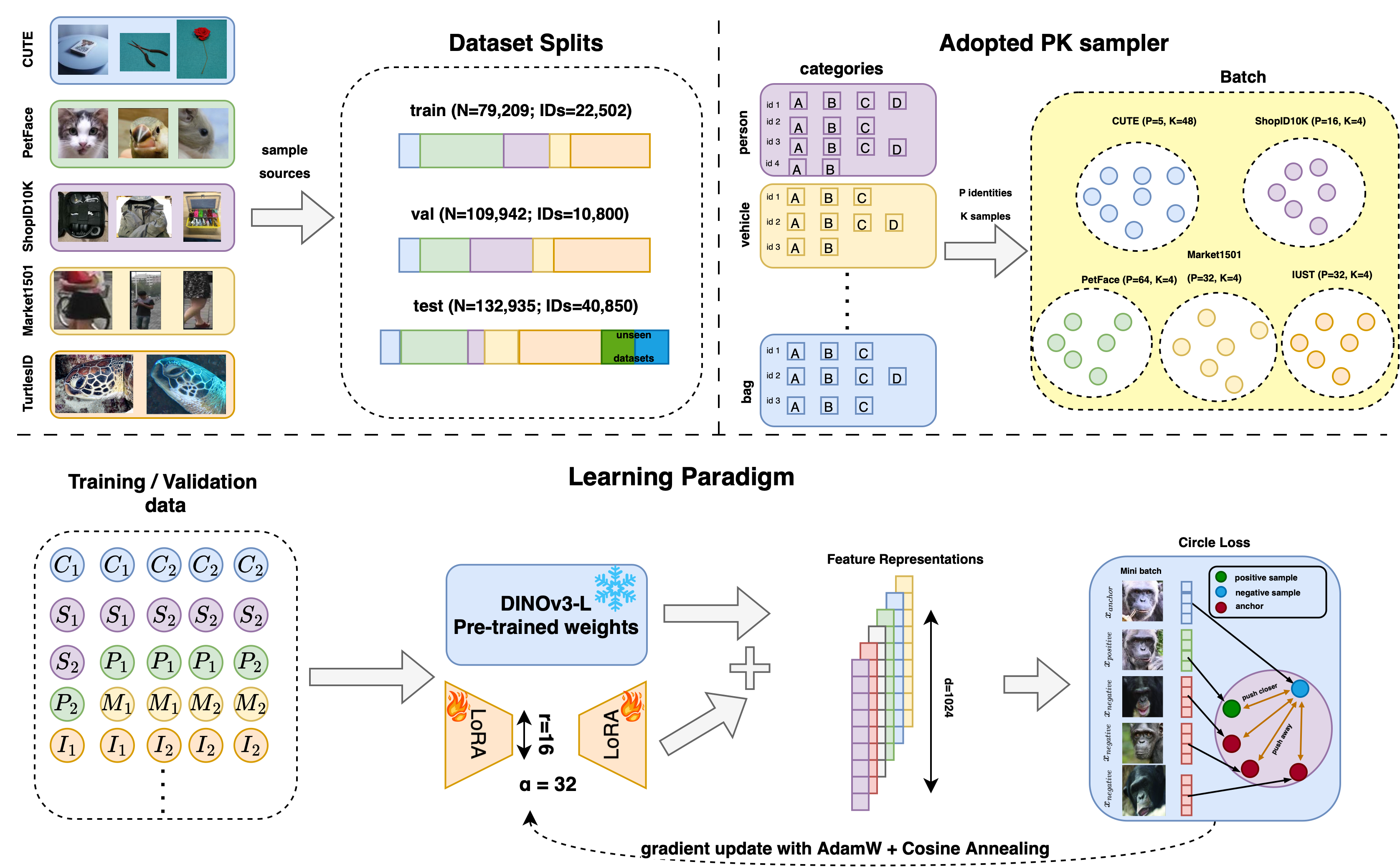}
  \caption{Overview of the proposed training pipeline. We parse the train samples from 5 sources, balanced by categories. Then, we provide a category-balanced sampler to avoid imbalance of categories. The learning paradigm starts with sampled data, fine-tunes the frozen DINOv3-L with LoRA adapters, and uses circle loss on the feature representations.}
  \label{fig:pipeline}
\end{figure*}

\section{Introduction}
\label{sec:intro}

Object re-identification (ReID) retrieves gallery images that depict the same physical instance as a query, despite changes in viewpoint, illumination, background, and camera. ReID has been studied most extensively in specialized settings such as person ReID~\cite{person-reid-1,person-reid-2,person-reid-3,PAT_ICCV_2023,ADSR_ACM_2025,DACS_AAAI_2024}, vehicle ReID~\cite{survey_person_vehicle_reid,vehicle_reid_1,vehicle_reid_2,vehicle_reid_3}, and animal recognition~\cite{animal_reid_1,animal_reid_2}. In real-world video surveillance, ReID is the step that links observations of the same target across non-overlapping cameras and over time, underpinning multi-camera tracking, forensic search and wildlife monitoring~\cite{ye2021deep,survey_person_vehicle_reid,veri776_dataset}. Deployed camera networks, however, observe whatever enters the scene, so a surveillance system cannot assume that its next query belongs to a category it was trained on. Existing settings achieve high accuracy within a fixed category, but this specialization makes deployment difficult in such open environments, where the next query may be a person, a product, or a wild animal. To bridge this gap, we aim for a single encoder that can re-identify arbitrary objects.

We therefore study the broader problem of \emph{generalizable object ReID}: learning an
instance-level representation that transfers from seen training categories to unseen test categories,
moving toward a single model that can \emph{re-identify anything}. \Cref{fig:reidentify-anything}
shows why this is hard.

\textbf{Generalizable ReID} has a central aim of evaluation without leakage. If train and test share the
same object categories or identities \cite{same_object_reid_1, PAT_ICCV_2023}, strong retrieval performance may reflect memorization of a
closed domain rather than transfer to new visual concepts. We therefore evaluate under a strict
class/identity-disjoint protocol. 

Four object datasets -- CUTE \cite{cute_dataset}, PetFace \cite{petface_dataset}, ShopID10K \cite{huang2025vicp}, and
WildlifeReID-10k \cite{wildlifereid10k_dataset} -- are split by category into disjoint training, validation, and test sets. Market-1501
\cite{market1501_dataset} is used for training only and VeRi-776 \cite{veri776_dataset} for validation only, and two wildlife galleries,
GZGC \cite{gzgc_dataset} and LeopardID2022 \cite{leopardid2022_dataset}, are held out entirely for testing -- never used for training,
validation, or tuning -- to probe out-of-distribution generalization. No category, identity, or
image is shared across the three splits.
Per-dataset details and full statistics are in \cref{sec:datasets} and \cref{tab:datasets}.

\textbf{Large vision foundation models} pre-trained on broad visual data have emerged as powerful
general-purpose feature extractors and offer a natural starting point for this problem. The
self-supervised DINOv2~\cite{dinov2} and DINOv3~\cite{dinov3} backbones yield dense, transferable
representations without task-specific supervision, while the image--text models SigLIP\,2~\cite{siglip2}
and TIPSv2~\cite{tipsv2}, following the CLIP~\cite{clip} paradigm, align image and text on
internet-scale paired data. We evaluate frozen descriptors from these four families as zero-shot
baselines by ranking gallery images by cosine similarity of normalized embeddings. They give useful
instance descriptors and stay competitive on visually distinctive categories, yet degrade wherever
identities differ by fine detail -- frozen semantic representations alone are not enough for reliable
general-purpose ReID, which motivates the parameter-efficient adaptation we introduce.

\textbf{This work.} We design a generalizable ReID pipeline built around a shared foundation-model encoder, supervised
metric learning, and retrieval-time reranking. Building on top of the DINOv3-L, which gave the strongest performance with low-rank adaptation, we adapt the embedding
space with Circle Loss on the seen training categories from the five training datasets, keeping the
pre-trained weights frozen and training only $0.52\%$ of them. At inference time, the
same encoder is applied to unseen query and gallery images, and Recursive Reciprocal-Expansion (RRE)
reranking \cite{rre_reranker} is used to refine nearest-neighbor structure in the learned embedding space. Retrieval is
category-agnostic, every query ranks the entire test split of its dataset with no category label
given, and across the nine test columns our
full method achieves 44.6 mAP and 73.6 Top-1 overall, substantially improving over the strongest
frozen baseline while using a single shared configuration selected on the class-disjoint validation
split alone. Our experiments show that broad object ReID benefits from both
foundation-model initialization and explicit instance-level metric transfer, and they establish a
benchmark for measuring progress toward re-identifying arbitrary objects in unseen categories.

In summary, our main contributions are as follows:

\begin{itemize}
    \item We establish a class- and identity-disjoint benchmark of nine heterogeneous test columns scored under a \emph{category-agnostic} protocol, where the test categories are never seen during training, no category label is given at inference and a random ranker scores $0.44$ mAP.
    \item We propose \textbf{AnyReID}, a parameter-efficient adaptation framework that leaves the DINOv3 weights frozen and trains $1.6$M LoRA parameters on a category-balanced $P{\times}K$ sampler with a metric-learning objective, followed by RRE re-ranking at inference, requiring no per-dataset or per-category tuning.
    \item AnyReID achieves $44.6$ mAP and $73.6$ Top-1 averaged over the nine test columns, $+7.8$ mAP over the same backbone frozen, with the backbone, the loss and the re-ranking configuration each selected on the class-disjoint validation split alone.
\end{itemize}

\begin{figure}[H]
  \centering
  \includegraphics[width=\linewidth]{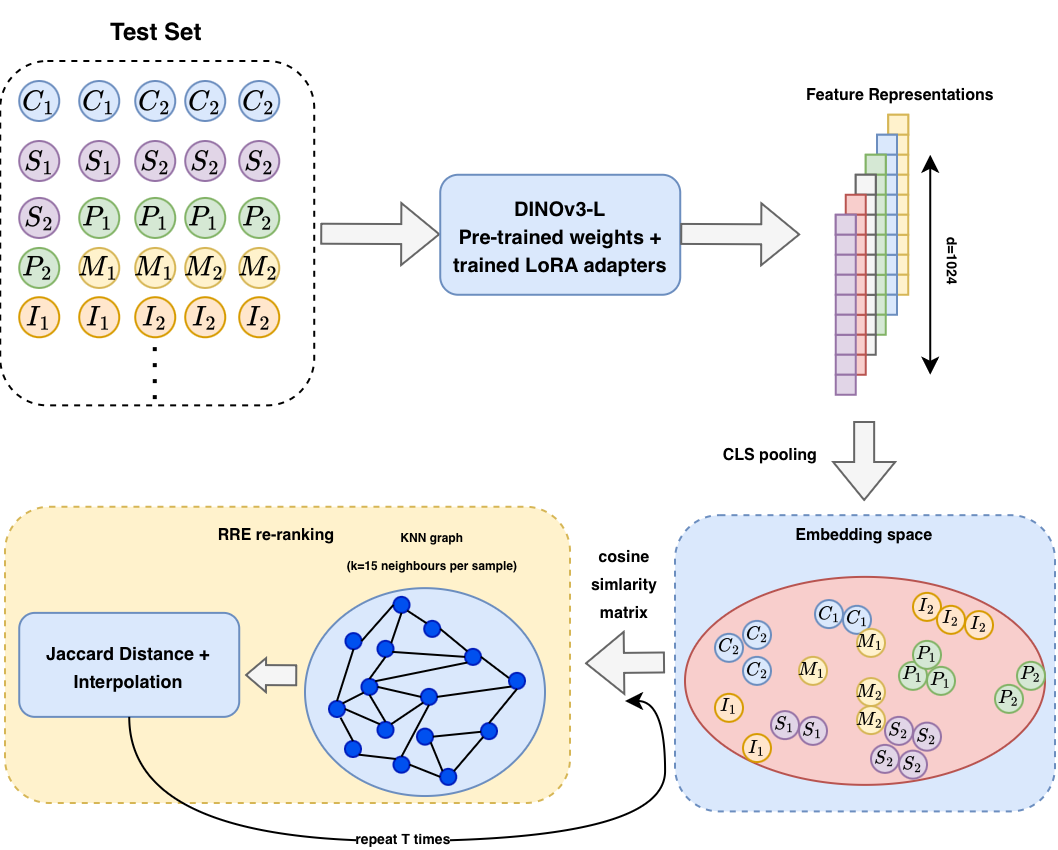}
  \caption{Overview of the proposed test evaluation pipeline. The sampled test sets are used with fine-tuned DINOv3-L to get feature representations using the CLS pooling. We get the cosine similarity matrix from the created embedding space, and using RRE re-ranker we get the final similarity matrix.}
  \label{fig:test-pipeline}
\end{figure}

\section{Related Work}
\label{sec:related}

\paragraph{Object Re-Identification.}
Re-identification has been most intensively studied for persons~\cite{person-reid-1,person-reid-2,person-reid-3} and vehicles~\cite{survey_person_vehicle_reid,vehicle_reid_1,vehicle_reid_2,vehicle_reid_3}, where Transformer-based architectures and part-level feature designs have driven consistent progress on closed-set benchmarks.
Animal and wildlife ReID has attracted growing interest, with methods for individual-level recognition across diverse species~\cite{animal_reid_1,animal_reid_2}.
Efforts toward broader object ReID include the CUTE benchmark~\cite{cute_dataset}, which provides 50 everyday-object categories for instance-level comparison, and real-world deployment studies in office~\cite{office-reid} and kitchen environments~\cite{kitchen-reid}.
Multi-modal approaches exploit Vision--Language Models (VLMs): CLIP-ReID~\cite{clipreid} aligns visual embeddings with category-level text cues, while VICP~\cite{huang2025vicp} leverages large language models to construct in-context visual prompts that guide cross-category feature extraction at test time.
Mixture-of-Experts (MoE) designs~\cite{same_object_reid_1} learn domain-discriminative features through multiple specialised expert networks.
Despite these advances, most methods train and evaluate within a fixed object category, exploiting category-specific appearance priors that do not transfer to unseen categories.
Closest to us are VICP~\cite{huang2025vicp}, which prompts a large language model with in-context visual examples at test time, and MGOR~\cite{chen2026ogreid}, which meta-learns category-agnostic identity representations by perturbing the category composition of each episode. Our work instead trains a single shared encoder on diverse seen categories and evaluates it on entirely unseen ones: we add no test-time prompting and no episodic meta-learning, and adapt a frozen foundation backbone with $0.52\%$ trainable weights.

\textbf{Domain-generalizable (DG) ReID} trains a model on labelled source domains and evaluates it directly on an unseen target domain without any further adaptation.
Part-aware Transformer designs~\cite{PAT_ICCV_2023} improve cross-domain generalization by grounding representations in fine-grained structural cues that remain consistent across camera styles.
More recently, CLIP~\cite{clip} has been leveraged to learn domain-invariant prompts and obtain improved fine-grained features via vision--language contrastive alignment~\cite{clipreid}.
All these methods assume a fixed object category, typically persons, leaving them vulnerable to the category-level distribution shifts we study; the OG-ReID paradigm~\cite{chen2026ogreid} first formalises this more challenging cross-category setting.

\textbf{Re-Ranking and Metric Learning.}
Metric learning losses shape the embedding space for retrieval by enforcing identity-consistent proximity.
The batch-hard Triplet Loss~\cite{triplet_loss} mines the hardest positive and negative pairs within each mini-batch and separates them by a fixed margin.
Circle Loss~\cite{circle_loss} unifies pair- and class-level supervision with per-pair adaptive weighting, driving each positive pair toward unit similarity and each negative pair toward zero independently.
Re-ranking exploits the local manifold structure of the embedding space to refine an initial retrieval list.
$k$-Reciprocal Encoding~\cite{k-recipr-1} encodes each probe as a weighted neighbour vector and measures pairwise Jaccard distance, fusing it with the original cosine distance for an improved ranking.
Recursive Reciprocal-Expansion (RRE) re-ranking~\cite{rre_reranker} generalises this with recursive refinement, iteratively re-deriving neighbour sets from the previously refined distance~\cite{k-recipr-1,k-recipr-2,k-recipr-3}; we adopt it as the final inference stage of our pipeline.

\section{Method}
\label{sec:method}

\subsection{Problem Formulation}
\label{sec:problem}
Object re-identification (ReID) retrieves, for a query image of an object instance, the gallery
images that depict the \emph{same} instance despite changes in viewpoint, pose, illumination,
background, and camera. We address its \emph{generalizable} form~\cite{huang2025vicp,chen2026ogreid}:
rather than training a separate model per object type, we learn a single instance-level
representation on a set of \emph{seen} categories and require it to transfer to \emph{unseen}
categories at test time.

\textbf{Setup.} An object \emph{category} $c$, such as a pet species or a product type, contains a set of identities
$\mathcal{Y}_c$. An identity $y\in\mathcal{Y}_c$ is a single physical instance, and identities are
unique within their category. From a pool of categories $\mathcal{C}$ we form three \emph{mutually
disjoint} subsets $\mathcal{C}_{\mathrm{train}}$, $\mathcal{C}_{\mathrm{val}}$,
$\mathcal{C}_{\mathrm{test}}$ that share no categories, identities, or images -- the
\emph{class-disjoint} protocol detailed in \cref{sec:datasets}. The model is trained only on the
seen split
\begin{equation}
\mathcal{D}_{\mathrm{train}}=\bigl\{(x,y,c)\;:\;c\in\mathcal{C}_{\mathrm{train}}\bigr\},
\end{equation}
where $x$ is an image of identity $y$ in category $c$.

\textbf{Inference and evaluation.}
A learned encoder $f_\theta$ maps an image to an embedding that we $\ell_2$-normalise and compare by
cosine similarity,
\begin{equation}
z=\frac{f_\theta(x)}{\lVert f_\theta(x)\rVert},
\qquad
s(q,g)=z_q^{\top}z_g .
\end{equation}
Each query ranks the whole test split with itself removed, no category label is given at query
time and the retrieval label is the pair $(c,y)$, scored by mAP and Top-1 (\cref{sec:protocol}).

\subsection{Baseline: Frozen Foundation Features}
\label{sec:baseline}
Our baseline uses a strong vision encoder without any task-specific training. Keeping $f_\theta$
frozen, we rank the gallery $\mathcal{G}$ by descending cosine similarity of $\ell_2$-normalised CLS
embeddings $s(q,g)=z_q^{\top}z_g$,
\begin{equation}
\pi(q)=\operatorname*{argsort}_{g\in\mathcal{G}}\,\bigl(-\,s(q,g)\bigr),
\end{equation}
the inference of \cref{sec:problem} with $f_\theta$ left unadapted.

We benchmark four foundation-model families: the self-supervised DINOv2 and DINOv3 backbones and
the image--text pre-trained SigLIP\,2 and TIPSv2 backbones. \Cref{tab:main} lists one L-scale
representative per family and the supplementary material reports every other scale.
\Cref{tab:main} also covers recent published ReID methods -- PAT~\cite{PAT_ICCV_2023},
DACS~\cite{DACS_AAAI_2024}, ADSR~\cite{ADSR_ACM_2025} and the two generalizable object-ReID methods
VICP~\cite{huang2025vicp} and MGOR~\cite{chen2026ogreid} -- rerun under our protocol. As
detailed in \cref{sec:main_results}, frozen features leave a wide margin on unseen categories,
which motivates the adaptation of \cref{sec:proposed}.

\begin{figure}[H]
  \centering
  \includegraphics[width=\linewidth]{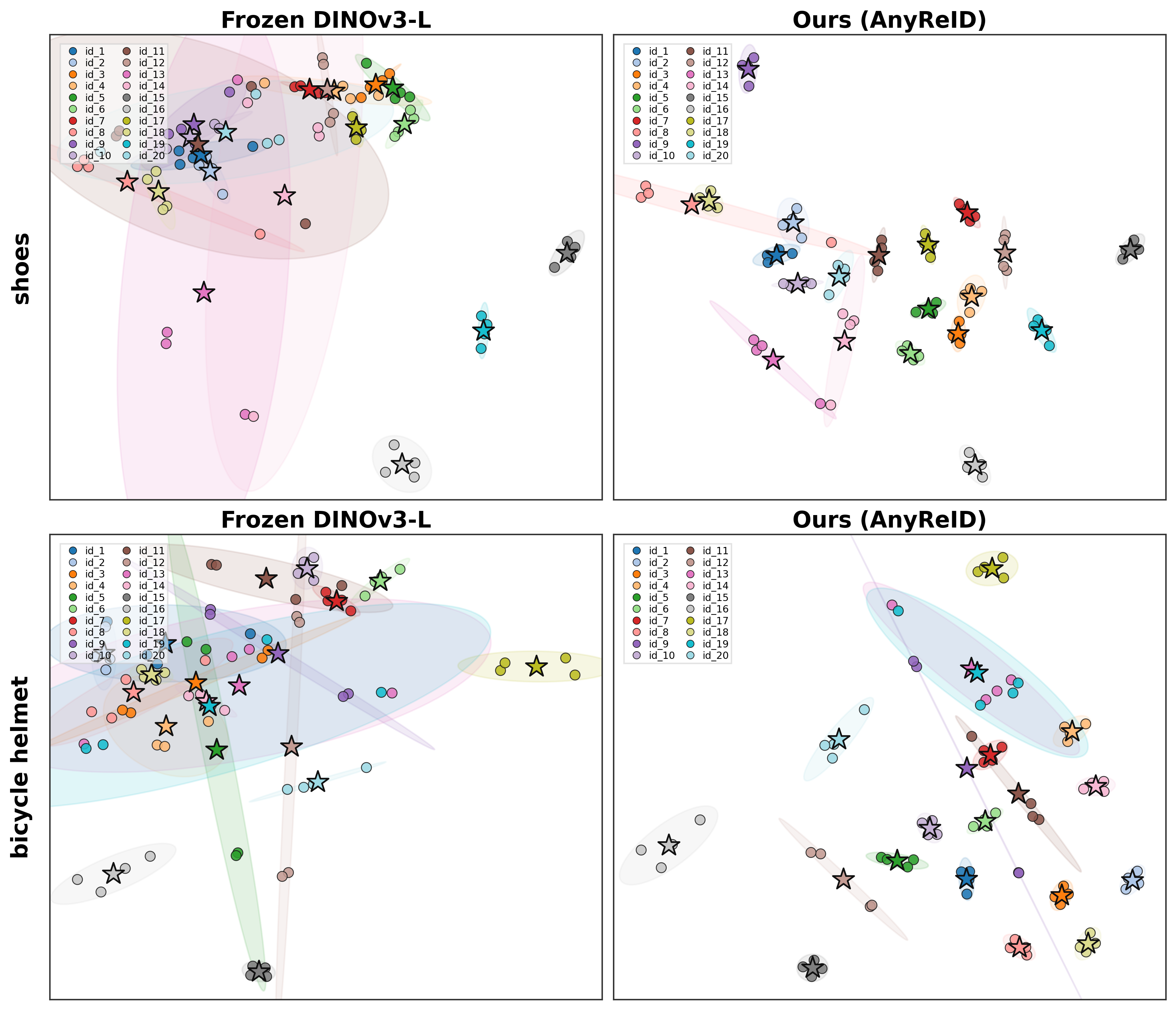}
  \caption{\textbf{Instance structure on unseen ShopID10K categories.} t-SNE of frozen against
  adapted embeddings for 20 unseen identities per category, four images each. Colour is identity,
  ellipses are covariance and stars are centroids.}
  \label{fig:shopid-embedding-viz}
\end{figure}

\Cref{fig:shopid-embedding-viz} shows what that margin looks like in the embedding space. For 20
unseen ShopID10K identities of a single test category, the frozen encoder places different products
in one overlapping mass, the per-identity ellipses cross each other and the centroids collapse into
a narrow band. Our adapted encoder breaks the same images into small isolated groups, one per
identity, separated by empty space. 

\subsection{Proposed Approach}
\label{sec:proposed}

\Cref{fig:pipeline} overviews AnyReID, which adapts a single frozen foundation backbone to instance
discrimination with four components applied in sequence.
\textbf{(1)} A \emph{category-balanced $P{\times}K$ sampler} equalises dataset contribution and
constructs single-category batches, ensuring the metric-learning objective discriminates identities
rather than categories.
\textbf{(2)} \emph{LoRA adapters} inject trainable low-rank residuals into the frozen backbone,
confining adaptation to $0.52\%$ of the weights.
\textbf{(3)} A \emph{metric-learning objective} -- Circle Loss or Triplet Loss -- shapes the
embedding space to cluster same-identity images and separate different-identity ones, regardless of
which category a batch contains.
\textbf{(4)} \emph{RRE re-ranking} at inference exploits reciprocal-neighbour topology in the unseen
gallery to correct retrieval errors that cosine distance alone cannot resolve, using a single
configuration selected on the validation split so no test-category information is required.

\textbf{Training split.}
We pool the seen categories of the five training sources $\mathcal{S}$ -- CUTE, PetFace,
ShopID10K, six turtle collections of WildlifeReID-10k and Market-1501 -- into one training set.
Writing each image's label as $\ell=(s,c,y)$ -- its source $s$, category $c$, and identity $y$ -- the
training pool is
\begin{equation}
\mathcal{D}_{\mathrm{train}}=\bigcup_{s\in\mathcal{S}}\ \bigcup_{c\in\mathcal{C}^{\mathrm{train}}_s}\
\bigcup_{y\in\mathcal{Y}_c}\bigl\{(x,\ell)\;:\;\ell=(s,c,y)\bigr\},
\end{equation}
where $\mathcal{C}^{\mathrm{train}}_s$ are the seen categories of source $s$ and $\mathcal{Y}_c$ the
identities of category $c$. Each image is supervised by its identity within its source and
category. The validation and test compositions are given in \cref{sec:datasets}.

\textbf{Category-balanced sampler.}
Because sources differ in size by orders of magnitude (PetFace $35$K vs.\ CUTE $2$K
training images), each training step first draws a source $s$ in proportion to fixed weights $w_s$
and selects a category $c$ uniformly within it,
\begin{equation}
\Pr(s)=\frac{w_s}{\sum_{s'\in\mathcal{S}} w_{s'}},
\qquad
c\sim\mathrm{Unif}(\mathcal{C}_s),
\end{equation}
then samples $P_s$ identities without replacement from $c$ and $K_s$ images for each (drawing with
replacement when an identity has fewer than $K_s$ images). The per-source $(P_s,K_s)$ and weights
$w_s$ are listed in the supplementary material.

\textbf{Batch creation.}
A single draw yields a batch $\mathcal{B}$ containing images from exactly one category:
\begin{equation}
\mathcal{B}=\bigcup_{p=1}^{P_s}\{x_{p,1},\dots,x_{p,K_s}\},
\qquad
|\mathcal{B}|=P_s\,K_s,
\end{equation}
giving every image $K_s{-}1$ same-identity (positive) and $(P_s{-}1)K_s$ cross-identity (negative)
partners. 

\textbf{Low-rank backbone adaptation (LoRA).}
Our batches are single-category by construction, so the loss never sees a cross-category negative,
yet the category-agnostic protocol ranks every query against the whole pooled gallery: the
pre-trained backbone is the only source of the cross-category structure retrieval depends on.
Updating all $303$\,M parameters under an objective indifferent to that structure -- against a pool
spanning only seven categories -- leaves the optimiser free to fit those categories rather than an
identity metric, the failure the class-disjoint protocol exists to detect. We therefore keep
$f_\theta$ frozen and inject low-rank adapters~\cite{hu2022lora} into the query and value
projections of every attention block. A frozen weight
$W\in\mathbb{R}^{d\times k}$ receives a trainable low-rank residual,
\begin{equation}
W' = W + \tfrac{\alpha}{r}\,BA,
\qquad
B\in\mathbb{R}^{d\times r},\;\; A\in\mathbb{R}^{r\times k},\;\; r\ll d,
\end{equation}
with rank $r{=}16$, scaling $\alpha{=}32$ and dropout $0.2$, so only $A$ and $B$ are trained:
$1.6$M parameters, $0.52\%$ of the backbone. A low-rank update still drifts the representation; the
constraint bounds the rank of that drift, not its existence.

\begin{table}[t]
  \centering
  \caption{Training, validation, and test set statistics for our class-disjoint protocol. Per-dataset details are in \cref{sec:datasets}.}
  \label{tab:datasets}
  \footnotesize
  \setlength{\tabcolsep}{2.4pt}
  \begin{tabular}{@{}llrrr@{}}
    \toprule
    Split & Subset & \# IDs & \# Images & \# Categories \\
    \midrule
    \multirow{11}{*}{Train}
      & {\fontfamily{cmtt}\selectfont CUTE} \cite{cute_dataset}       & 20     & 2,000   & 2  \\
      & {\fontfamily{cmtt}\selectfont PetFace} \cite{petface_dataset}    & 17,683 & 35,366  & 1  \\
      & {\fontfamily{cmtt}\selectfont ShopID10K} \cite{huang2025vicp}  & 1,120  & 6,198   & 2  \\
      & {\fontfamily{cmtt}\selectfont ZindiTurtleRecall}
\cite{wildlifereid10k_dataset} & 2,265 & 12,803 & \multirow{6}{*}{} \rdelim\}{6}{3.9mm}[1]
 \\
      & {\fontfamily{cmtt}\selectfont SeaTurtleID2022} \cite{wildlifereid10k_dataset} & 438 & 8,729 & \\
      & {\fontfamily{cmtt}\selectfont SouthernProvinceTurtles} \cite{wildlifereid10k_dataset} & 51 & 481 & \\
      & {\fontfamily{cmtt}\selectfont ReunionTurtles} \cite{wildlifereid10k_dataset} & 84 & 336 & \\
      & {\fontfamily{cmtt}\selectfont AmvrakikosTurtles} \cite{wildlifereid10k_dataset} & 50 & 200 & \\
      & {\fontfamily{cmtt}\selectfont ZakynthosTurtles} \cite{wildlifereid10k_dataset} & 40 & 160 & \\
      & {\fontfamily{cmtt}\selectfont Market-1501} \cite{market1501_dataset} & 751    & 12,936  & 1  \\
    \cmidrule(l){2-5}
      & Total (Train) & 22,502 & 79,209 & 7 \\
    \midrule
    \multirow{10}{*}{Val}
      & {\fontfamily{cmtt}\selectfont CUTE} \cite{cute_dataset}       & 80     & 7,804   & 24 \\
      & {\fontfamily{cmtt}\selectfont PetFace} \cite{petface_dataset}    & 3,178  & 10,438  & 7  \\
      & {\fontfamily{cmtt}\selectfont ShopID10K} \cite{huang2025vicp}  & 5,659  & 29,986  & 16 \\
      & {\fontfamily{cmtt}\selectfont ATRW} \cite{wildlifereid10k_dataset} & 182 & 5,415 & 1 \\
      & {\fontfamily{cmtt}\selectfont BelugaID} \cite{wildlifereid10k_dataset} & 788 & 8,559 & 1 \\
      & {\fontfamily{cmtt}\selectfont IPanda50} \cite{wildlifereid10k_dataset} & 50 & 6,874 & 1 \\
      & {\fontfamily{cmtt}\selectfont NyalaData} \cite{wildlifereid10k_dataset} & 237 & 1,942 & 1 \\
      & {\fontfamily{cmtt}\selectfont Chicks4FreeID} \cite{wildlifereid10k_dataset} & 50 & 1,146 & 1 \\
      & {\fontfamily{cmtt}\selectfont VeRi-776} \cite{veri776_dataset} & 576    & 37,778  & 1  \\
    \cmidrule(l){2-5}
      & Total (Val) & 10,800 & 109,942 & 53 \\
    \midrule
    \multirow{10}{*}{Test}
      & {\fontfamily{cmtt}\selectfont CUTE} \cite{cute_dataset}       & 80     & 8,000   & 24 \\
      & {\fontfamily{cmtt}\selectfont PetFace} \cite{petface_dataset}    & 34,825 & 69,904  & 5  \\
      & {\fontfamily{cmtt}\selectfont ShopID10K} \cite{huang2025vicp}  & 2,873  & 14,321  & 16 \\
      & {\fontfamily{cmtt}\selectfont Cow} \cite{wildlifereid10k_dataset} & 465 & 23,465 & 1 \\
      & {\fontfamily{cmtt}\selectfont SealID} \cite{wildlifereid10k_dataset} & 57 & 2,080 & 1 \\
      & {\fontfamily{cmtt}\selectfont PrimFace} \cite{wildlifereid10k_dataset} & 57 & 1,079 & 1 \\
      & {\fontfamily{cmtt}\selectfont AAUZebraFish} \cite{wildlifereid10k_dataset} & 6 & 336 & 1 \\
      & {\fontfamily{cmtt}\selectfont GZGC} \cite{gzgc_dataset}       & 2,056  & 6,925   & 2  \\
      & {\fontfamily{cmtt}\selectfont LeopardID2022} \cite{leopardid2022_dataset} & 431  & 6,825   & 1  \\
    \cmidrule(l){2-5}
      & Total (Test) & 40,850 & 132,935 & 52 \\
    \bottomrule
  \end{tabular}
\end{table}

\textbf{Circle Loss.}
Circle Loss~\cite{circle_loss} re-weights each pair by its distance from its own optimum,
$\alpha_p{=}[1{+}m{-}s_p]_+$ for positives and $\alpha_n{=}[s_n{+}m]_+$ for negatives, instead of a
single fixed margin, and drives every pair toward $s_p\!\to\!1$ and $s_n\!\to\!0$:
\begin{equation}
L_i=\mathrm{softplus}\!\Big(\log\!\!\sum_{j\in\mathcal{N}_i}\!\!e^{\,\gamma\alpha_n(s_n-\Delta_n)}
+\log\!\!\sum_{j\in\mathcal{P}_i}\!\!e^{-\gamma\alpha_p(s_p-\Delta_p)}\Big),
\end{equation}
with relaxations $\Delta_p{=}1{-}m$, $\Delta_n{=}m$, margin $m{=}0.4$, scale $\gamma{=}32$, and the
loss averaged over anchors.

\textbf{Triplet Loss.}
The batch-hard triplet loss~\cite{triplet_loss} concentrates gradient on the hardest positive
and hardest negative per anchor. On $\ell_2$-normalised embeddings Euclidean distance and cosine
similarity are monotonically related ($d_{ij}^2{=}2{-}2\,z_i^{\top}z_j$), so training and the cosine
ranking used at test time optimise the same criterion. For each anchor $a$ we set
\begin{equation}
d^{+}_a=\!\!\max_{p:\,y_p=y_a}\! d_{ap},
\qquad
d^{-}_a=\!\!\min_{n:\,y_n\neq y_a}\! d_{an},
\end{equation}
and push them apart by margin $m$:
\begin{equation}
L=\frac{1}{|\mathcal{A}|}\sum_{a\in\mathcal{A}}\big[d^{+}_a-d^{-}_a+m\big]_+,
\end{equation}
with $m{=}0.4$ over anchors $\mathcal{A}$ that have at least one positive and one negative in the
batch.

\begin{table*}[t]
\centering
\caption{Comparison with frozen foundation backbones and prior ReID methods on the \emph{unseen}
test split. $\uparrow$: higher is better. Best per column in \textbf{bold}, second best
\underline{underlined}. Values in parentheses are the absolute Overall gain of AnyReID over the second-best
entry. The compared models, the protocol and the table layout are described in \cref{sec:main_results}.}
\label{tab:main}
\scriptsize
\setlength{\tabcolsep}{3pt}
\renewcommand{\arraystretch}{1.08}

\begin{tabularx}{\textwidth}{@{}l c *{10}{>{\centering\arraybackslash}X}@{}}
\toprule
\multirow{2}{*}{Method} & \multirow{2}{*}{Venue}
& \multicolumn{2}{c}{CUTE} & \multicolumn{2}{c}{PetFace} & \multicolumn{2}{c}{ShopID10K}
& \multicolumn{2}{c}{GZGC} & \multicolumn{2}{c}{LeopardID2022} \\
\cmidrule(lr){3-4}\cmidrule(lr){5-6}\cmidrule(lr){7-8}\cmidrule(lr){9-10}\cmidrule(lr){11-12}
& & mAP$\uparrow$ & Top-1$\uparrow$ & mAP$\uparrow$ & Top-1$\uparrow$ & mAP$\uparrow$ & Top-1$\uparrow$ & mAP$\uparrow$ & Top-1$\uparrow$ & mAP$\uparrow$ & Top-1$\uparrow$ \\
\midrule
TIPSv2 L/14 \cite{tipsv2}        & CVPR 2026    & 53.4 & \textbf{93.3} & 28.2 & 23.7 & 38.4 & 50.8 & 21.1 & 43.8 & 15.8 & 70.9 \\
SigLIP 2 L/16 \cite{siglip2}     & arXiv 2025   & 52.4 & 91.1 & 17.2 & 13.3 & \underline{42.2} & \underline{52.7} & 15.8 & 32.9 & 13.7 & 65.0 \\
DINOv2 ViT-L/14 \cite{dinov2}    & TMLR 2024    & 58.4 & 90.4 & 41.0 & 35.7 & 24.6 & 37.6 & 17.5 & 39.4 & 13.0 & 68.0 \\
DINOv3 ViT-L/16 \cite{dinov3}    & arXiv 2025   & \underline{61.1} & 91.8 & 41.3 & 36.1 & 27.3 & 39.4 & \underline{23.7} & \underline{47.9} & 16.5 & 74.5 \\
\midrule
PAT \cite{PAT_ICCV_2023}         & ICCV 2023    & 33.6 & 89.1 & 20.6 & 16.6 & 15.0 & 26.3 & 14.2 & 34.0 & 9.9& 66.3 \\
DACS \cite{DACS_AAAI_2024}       & AAAI 2024    & 31.9 & 88.9 & 19.6 & 15.7 & 14.3 & 25.4 & 13.5 & 32.8 & 9.4 & 65.6 \\
ADSR \cite{ADSR_ACM_2025}        & ACM MM 2025  & 35.3 & 89.3 & 21.7 & 17.6 & 15.8 & 27.2 & 14.9 & 35.1 & 10.4 & 67.1 \\
VICP \cite{huang2025vicp}        & ICCV 2025    & \textbf{64.2} & 92.0 & 37.2 & 32.1 & 39.6 & 50.7 & 19.0 & 41.3 & 13.2 & 70.8 \\
MGOR \cite{chen2026ogreid}        & CVPR 2026    & 38.7 & 89.0 & \underline{45.5} & \underline{40.2} & 17.3 & 28.9 & 10.8 & 28.3 & \textbf{19.4} & \textbf{77.3} \\
\midrule
\rowcolor{oursblue}
\textbf{Ours} (AnyReID) & -- & 60.8 & \underline{92.6} & \textbf{55.6} & \textbf{50.2} & \textbf{47.3} & \textbf{56.3} & \textbf{30.2} & \textbf{55.4} & \underline{17.5} & \underline{75.0} \\
\bottomrule
\end{tabularx}
\begin{tabularx}{\textwidth}{@{}l c *{10}{>{\centering\arraybackslash}X}@{}}
\toprule
\multirow{2}{*}{Method} & \multirow{2}{*}{Venue}
& \multicolumn{2}{c}{Cow} & \multicolumn{2}{c}{SealID} & \multicolumn{2}{c}{PrimFace}
& \multicolumn{2}{c}{AAUZebraFish} & \multicolumn{2}{c}{Overall} \\
\cmidrule(lr){3-4}\cmidrule(lr){5-6}\cmidrule(lr){7-8}\cmidrule(lr){9-10}\cmidrule(lr){11-12}
& & mAP$\uparrow$ & Top-1$\uparrow$ & mAP$\uparrow$ & Top-1$\uparrow$ & mAP$\uparrow$ & Top-1$\uparrow$ & mAP$\uparrow$ & Top-1$\uparrow$ & mAP$\uparrow$ & Top-1$\uparrow$ \\
\midrule
TIPSv2 L/14 \cite{tipsv2}        & CVPR 2026    & 23.3 & 72.2 & 8.8 & 45.6 & 34.5 & 82.6 & 47.0 & 87.8 & 30.1 & 63.4 \\
SigLIP 2 L/16 \cite{siglip2}     & arXiv 2025   & 19.9 & 67.3 & 7.5 & 38.4 & 29.4 & 72.4 & 42.1 & 83.9 & 26.7 & 57.4 \\
DINOv2 ViT-L/14 \cite{dinov2}    & TMLR 2024    & 24.0 & 76.3 & 6.1 & 32.0 & 57.7 & 94.0 & 55.3 & 91.1 & 33.1 & 62.7 \\
DINOv3 ViT-L/16 \cite{dinov3}    & arXiv 2025   & 26.6 & 77.4 & 9.3 & 47.3 & 62.3 & \underline{94.1} & 63.0 & 92.6 & \underline{36.8} & \underline{66.8} \\
\midrule
PAT \cite{PAT_ICCV_2023}         & ICCV 2023    & 16.0 & 70.6 & 5.6 & 37.2 & 31.1 & 90.9 & 37.8 & 81.6 & 20.4 & 56.9 \\
DACS \cite{DACS_AAAI_2024}       & AAAI 2024    & 15.2 & 69.9 & 5.3 & 36.2 & 29.6 & 90.7 & 35.9 & 80.5 & 19.4 & 56.2 \\
ADSR \cite{ADSR_ACM_2025}        & ACM MM 2025  & 16.8 & 71.2 & 5.9 & 38.1 & 32.7 & 91.1 & 39.7 & 82.6 & 21.5 & 57.7 \\
VICP \cite{huang2025vicp}        & ICCV 2025    & 21.3 & 74.3 & 7.4 & 42.4 & 56.1 & 93.6 & 50.4 & 87.6 & 34.3 & 65.0 \\
MGOR \cite{chen2026ogreid}        & CVPR 2026    & \underline{27.9} & \underline{78.1} & \underline{9.8} & \underline{48.4} & \underline{65.4} & \textbf{94.3} & \underline{66.2} & \underline{93.7} & 33.4 & 64.3 \\
\midrule
\rowcolor{oursblue}
\textbf{Ours} (AnyReID) & -- & \textbf{34.9} & \textbf{81.2} & \textbf{15.8} & \textbf{62.8} & \textbf{68.8} & 93.8 & \textbf{70.3} & \textbf{95.5} & \textbf{44.6}\,{\tiny(+7.8)} & \textbf{73.6}\,{\tiny(+6.8)} \\
\bottomrule
\end{tabularx}
\end{table*}

\textbf{Recursive Reciprocal-Expansion re-ranking (RRE).}
RRE~\cite{rre_reranker} generalises $k$-reciprocal encoding~\cite{k-recipr-1}: for each
sample $i$ it builds the $k_1$-reciprocal neighbour set and its $k_2$-expansion, encodes the sample
as a neighbour-weight vector $V_i$, and measures Jaccard distance between encodings,
\begin{equation}
d^{\mathrm{J}}_{ij}=1-\frac{\sum_l \min(V_{il},V_{jl})}{\sum_l \max(V_{il},V_{jl})}.
\end{equation}
This is fused with the base cosine distance and recomputed for $T$ passes, each pass re-deriving
neighbourhoods from the previously refined distance:
\begin{equation}
d^{(t)}=(1-\lambda)\,d^{\mathrm{J}}\!\big(d^{(t-1)};\,k_1,k_2\big)+\lambda\,d^{(0)},
\qquad t=1,\dots,T,
\end{equation}
and the final gallery ranking uses $d^{(T)}$, where $T{=}1$ recovers plain $k$-reciprocal re-ranking.
Crucially, a \emph{single} shared $(k_1,k_2,\lambda,T)$ is selected inductively on the
validation split alone (\cref{sec:ablation}), requiring no test-category information. This tests
whether the re-ranking benefit itself generalises to unseen distributions, and our experiments
confirm that it does. The overall evaluation pipeline is presented in Figure \ref{fig:test-pipeline}.
\section{Experiments}
\label{sec:experiments}

Our experiments evaluate generalization to unseen categories, with the split statistics summarized in Table \ref{tab:datasets}. Throughout this section, retrieval results are reported as mAP\,/\,Top-1 on a $0$--$100$ scale. The
Overall column averages mAP and Top-1 over every test column of the table it appears in.

\subsection{Datasets}
\label{sec:datasets}

We evaluate on eight re-identification benchmarks spanning everyday objects (CUTE), pet faces
(PetFace), e-commerce products (ShopID10K), wildlife (WildlifeReID-10k, GZGC, LeopardID2022),
pedestrians (Market-1501), and vehicles (VeRi-776). To measure
generalization to \emph{unseen} categories, we adopt a class-disjoint protocol: the categories of
the four multi-category datasets are partitioned into disjoint train / validation / test splits, so
that the three splits share \emph{no categories, identities, or images}.

\textbf{CUTE} contains 50 everyday-object categories captured from many viewpoints. We train on 2 categories and hold out 24 for validation and 24 for test. \textbf{PetFace} is a large pet-face benchmark of 13 animal species in which an
identity is an individual animal, split into 1 training species, 7 validation species, and 5 test species. \textbf{ShopID10K} comprises e-commerce product instances from Amazon reviews across
34 categories. \textbf{WildlifeReID-10k} pools wildlife collections into a single re-identification corpus, and we split it by species so that no species and no collection is shared across splits. Training uses sea turtles drawn from six collections. Validation uses five further species, one collection each: Amur tigers (ATRW), beluga whales (BelugaID), giant pandas (IPanda50), nyalas (NyalaData), and chickens (Chicks4FreeID). Testing uses four held-out species: cattle (Cow), Saimaa ringed seals (SealID), macaques (PrimFace), and zebrafish (AAUZebraFish). \textbf{Market-1501} (pedestrians) is used for training only and \textbf{VeRi-776} (vehicles) for validation only, so pedestrians and vehicles are seen while fitting the model but never scored at test time. \textbf{GZGC} (zebras and giraffes) and \textbf{LeopardID2022} (leopards) are \emph{test-only}
wildlife galleries, evaluated as full bbox crops.

\subsection{Evaluation Protocol}
\label{sec:protocol}

The model is fitted on the seen training categories
and is never updated on the test data, so what the tables report is the gain that carries over to
categories, identities and images the model has not met. The backbone, the loss and the RRE
configuration are all fixed on the class-disjoint validation split beforehand. Test datasets contain several images per instance but no separate query/gallery partition, so we use
category-agnostic leave-one-out: every image in turn is the query, ranked by cosine similarity
against the \emph{entire} test split of its dataset and removed from its own ranking. No category
label is given at query time and no cross-category distractor is removed, so a retrieved image
counts as a match only when it shares the query's $(\text{category},\text{identity})$ pair. Queries whose pair has no other image are skipped. \Cref{fig:test-pipeline} overviews the full pipeline, cosine ranking followed by RRE. All training, embedding extraction and re-ranking are detailed in the supplementary material.

\begin{figure*}[t]
  \centering
  \includegraphics[width=0.75\linewidth]{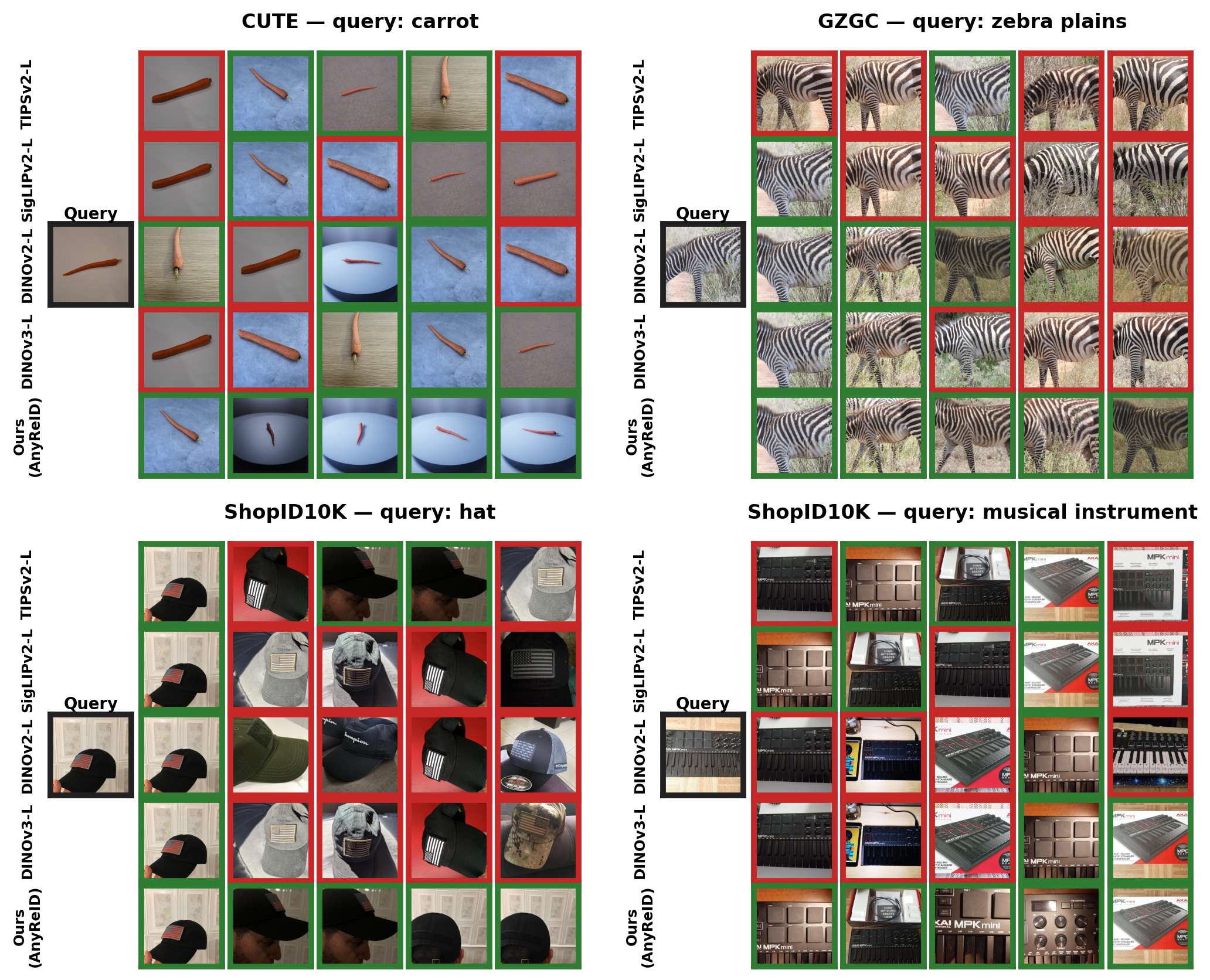}
  \caption{\textbf{Top-5 retrievals on unseen test categories.} Rows are models, columns are
  Rank-1 to Rank-5, green marks a correct instance and red a wrong one. Our model returns five
  correct images in every panel, the frozen backbones at most three.}
  \label{fig:qualitative}
\end{figure*}

\subsection{Comparison with Baselines}
\label{sec:main_results}

\Cref{tab:main} compares four frozen foundation-model families, one L-scale representative each with
every other scale in the supplementary material, and five published ReID methods, against our full
pipeline of DINOv3 ViT-L/16 fine-tuned with Circle Loss ($m{=}0.4$, $\gamma{=}32$) and RRE
re-ranking. Every row is scored on the unseen class-disjoint test split under the category-agnostic
pooled-gallery protocol of \cref{sec:protocol} and measured by us, none is transcribed from the
original papers.  Across all nine test columns the best frozen backbone reaches only $37.2$ mAP Overall (DINOv3
ViT-7B/16, provided in the supplementary material). The prior ReID methods, rerun under this same protocol, stay
behind the frozen backbones on these categories, the two generalizable methods reaching $34.3$
(VICP) and $33.4$ (MGOR) mAP Overall and PAT, DACS and ADSR between $19.4$ and $21.5$. Two columns stay out of reach, VICP reaching $64.2$ mAP on CUTE
against our $60.8$ and MGOR $19.4$ on LeopardID2022 against our $17.5$. Our AnyReID raises the Overall to $44.6$\,/\,$73.6$, with the largest gains exactly where the
frozen features fail. At the L-scale representative for each family, DINOv3-L is the strongest frozen backbone at $36.8$
mAP Overall against $33.1$ for DINOv2-L, $30.1$ for TIPSv2-L and $26.7$ for SigLIP\,2-L, and the full
scale sweep (provided in the supplementary material) confirms that frozen accuracy does not reliably
improve with model size. DINOv3-L then attains $44.6$ mAP after LoRA fine-tuning and RRE re-ranking
(\cref{tab:ablation-classdisjoint}), so we build AnyReID on it, and since RRE is the only extra pass
it stays among the cheapest pipelines.

\begin{table*}[t]
\centering
\caption{Fine-tuning and re-ranking ablation for DINOv3 ViT-L/16 under the \emph{category-agnostic}
protocol. Settings and selection criteria are in \cref{sec:ablation}. Best per column in
\textbf{bold}. The highlighted row is the configuration AnyReID ships.}
\label{tab:ablation-classdisjoint}
\scriptsize
\setlength{\tabcolsep}{3pt}
\renewcommand{\arraystretch}{1.05}
\begin{tabular}{@{}l*{20}{c}@{}}
\toprule
\multirow{2}{*}{Method}
& \multicolumn{2}{c}{CUTE}
& \multicolumn{2}{c}{PetFace}
& \multicolumn{2}{c}{ShopID10K}
& \multicolumn{2}{c}{GZGC}
& \multicolumn{2}{c}{LeopardID2022}
& \multicolumn{2}{c}{Cow}
& \multicolumn{2}{c}{SealID}
& \multicolumn{2}{c}{PrimFace}
& \multicolumn{2}{c}{AAUZebraFish}
& \multicolumn{2}{c}{Overall} \\
\cmidrule(lr){2-3}\cmidrule(lr){4-5}\cmidrule(lr){6-7}\cmidrule(lr){8-9}\cmidrule(lr){10-11}
\cmidrule(lr){12-13}\cmidrule(lr){14-15}\cmidrule(lr){16-17}\cmidrule(lr){18-19}\cmidrule(lr){20-21}
& mAP & Top-1 & mAP & Top-1 & mAP & Top-1 & mAP & Top-1 & mAP & Top-1
& mAP & Top-1 & mAP & Top-1 & mAP & Top-1 & mAP & Top-1 & mAP & Top-1 \\
\midrule
DINOv3 ViT-L/16
& 61.1 & 91.8 & 41.3 & 36.1 & 27.3 & 39.4 & 23.7 & 47.9 & 16.5 & 74.5
& 26.6 & 77.4 & 9.3 & 47.3 & 62.3 & 94.1 & 63.0 & 92.6 & 36.8 & 66.8 \\
\quad + Circle\dag
& 60.2 & \textbf{92.6} & 55.4 & 50.1 & 44.0 & \textbf{56.4} & 28.6 & \textbf{55.9} & 16.5 & \textbf{75.1}
& 33.1 & \textbf{81.3} & 13.7 & \textbf{63.0} & 66.3 & \textbf{94.3} & 66.9 & \textbf{95.8} & 42.8 & \textbf{73.8} \\
\rowcolor{oursblue}
\quad\quad + RRE
& 60.8 & 92.6 & 55.6 & 50.2 & \textbf{47.3} & 56.3 & \textbf{30.2} & 55.4 & \textbf{17.5} & 75.0
& \textbf{34.9} & 81.2 & \textbf{15.8} & 62.8 & \textbf{68.8} & 93.8 & \textbf{70.3} & 95.5 & \textbf{44.6} & 73.6 \\
\quad + Triplet\dag
& 63.0 & 92.2 & 55.4 & 50.2 & 35.1 & 48.1 & 27.9 & 55.3 & 14.8 & 72.4
& 28.7 & 79.1 & 7.6 & 46.8 & 66.8 & 94.1 & 67.7 & 92.9 & 40.8 & 70.1 \\
\quad\quad + RRE
& \textbf{63.4} & 92.0 & \textbf{55.7} & \textbf{50.3} & 37.1 & 48.0 & 29.6 & 54.9 & 15.5 & 72.2
& 30.0 & 78.9 & 8.3 & 45.9 & 67.9 & 94.1 & 68.9 & 92.3 & 41.8 & 69.9 \\
\bottomrule
\end{tabular}

\end{table*}

\subsection{Ablation Study}
\label{sec:ablation}

\Cref{tab:ablation-classdisjoint} ablates our pipeline on DINOv3 ViT-L/16, the backbone AnyReID
ships. From the frozen base we add supervised fine-tuning (``\dag'') with Circle or Triplet Loss,
then RRE re-ranking, always against the full pooled gallery. Each loss uses the configuration with
the highest validation mAP in its family, Circle at $m{=}0.4$, $\gamma{=}32$ and Triplet at
$m{=}0.4$, trained under the shared configuration detailed in the supplementary material. The other three
backbones are ablated the same way in the supplementary material. Fine-tuning gives $6.0$ mAP Overall and gains most where the frozen
features are weakest, ShopID10K from $27.3$ to $44.0$ and PetFace from $41.3$ to $55.4$ mAP. Circle
beats Triplet by $2.0$ mAP Overall, the ordering its validation curve already shows. RRE adds
$1.8$ mAP on top, so the pipeline reaches $44.6$\,/\,$73.6$ Overall against $36.8$\,/\,$66.8$
frozen. The RRE setting $(k_1,k_2,\lambda,T)$ is shared across datasets rather than tuned per dataset, and a
two-stage search selects it on the validation split alone.
For DINOv3-L this picks $(7,2,0.5,1)$. The search itself is detailed in the supplementary material.

\subsection{Qualitative Results}

\Cref{fig:qualitative} shows Top-5 rankings for four queries taken from three test datasets. The frozen backbones answer with
the category rather than the instance, another carrot, another black cap, another zebra, and each of
them places wrong images inside the top five. Our encoder returns only images of the queried
instance and holds that through all five ranks. The zebra panel is the strongest case, because GZGC
is never seen in training or validation, so the stripes are matched by transfer alone.  Training dynamics are provided in the supplementary material.

\section{Conclusion}
\label{sec:conclusion}

We studied generalizable object re-identification, re-identifying \emph{unseen}
categories with a single model on a class-disjoint benchmark of nine test columns spanning
everyday objects, pet faces, products, and wildlife, scored category-agnostically where a random ranker reaches $0.44$ mAP. Strong frozen foundation features transfer to
unseen object categories but leave a wide margin, weakest wherever identities differ by fine detail
such as seal pelage or cattle coats. Our method AnyReID, a low-rank adaptation of $0.52\%$ of the
weights, a category-balanced metric-learning objective, and Recursive Reciprocal-Expansion
re-ranking on top of a frozen DINOv3-L backbone reaches $44.6$ mAP and $73.6$ Top-1 Overall
against $36.8 / 66.8$ for the same backbone frozen, $37.2$ mAP for the best frozen model of any
scale, and $34.3$ mAP for the strongest prior ReID method. It gives the best mAP on seven of the
nine test columns, VICP staying ahead on CUTE and MGOR on LeopardID2022, and every component is
selected on the class-disjoint validation split alone.

\paragraph{Acknowledgement.}
This work was supported by National Research Council of Canada (NRC) through the Construction Sector Digitalization and Productivity Challenge program, project number CSDP-014-1.

{
    \small
    \bibliographystyle{ieeenat_fullname}
    \bibliography{main}

\begin{thebibliography}{38}
\providecommand{\natexlab}[1]{#1}
\providecommand{\url}[1]{\texttt{#1}}
\expandafter\ifx\csname urlstyle\endcsname\relax
  \providecommand{\doi}[1]{doi: #1}\else
  \providecommand{\doi}{doi: \begingroup \urlstyle{rm}\Url}\fi

\bibitem[Adam et~al.(2025)Adam, Čermák, Papafitsoros, and
  Picek]{wildlifereid10k_dataset}
Lukáš Adam, Vojtěch Čermák, Kostas Papafitsoros, and Lukas Picek.
\newblock Wildlifereid-10k: Wildlife re-identification dataset with 10k
  individual animals, 2025.

\bibitem[{Botswana Predator Conservation Trust}(2022)]{leopardid2022_dataset}
{Botswana Predator Conservation Trust}.
\newblock {Panthera pardus} csv custom export.
\newblock African Carnivore Wildbook, 2022.
\newblock Retrieved on 2022-04-28.

\bibitem[Cao et~al.(2026)Cao, Chen, Maninis, Chen, Karpur, Xia, Dua, Dabral,
  Han, Han, et~al.]{tipsv2}
Bingyi Cao, Koert Chen, Kevis-Kokitsi Maninis, Kaifeng Chen, Arjun Karpur, Ye
  Xia, Sahil Dua, Tanmaya Dabral, Guangxing Han, Bohyung Han, et~al.
\newblock Tipsv2: Advancing vision-language pretraining with enhanced
  patch-text alignment.
\newblock In \emph{Proceedings of the IEEE/CVF Conference on Computer Vision
  and Pattern Recognition}, pages 29325--29335, 2026.

\bibitem[Chen et~al.(2025)Chen, Cheng, Zhang, Xing, Xu, and
  Zhang]{ADSR_ACM_2025}
Long Chen, De Cheng, Shizhou Zhang, Yinghui Xing, Di Xu, and Yanning Zhang.
\newblock Amplitude-aware domain style replay for lifelong person
  re-identification.
\newblock In \emph{Proceedings of the 33rd ACM International Conference on
  Multimedia}, pages 2026--2035, 2025.

\bibitem[Chen et~al.(2026)Chen, Wu, and Ye]{chen2026ogreid}
Shuoyi Chen, Yurui Wu, and Mang Ye.
\newblock Object-generalized re-identification: A step towards universal
  instance perception.
\newblock In \emph{Proceedings of the IEEE/CVF Conference on Computer Vision
  and Pattern Recognition}, 2026.

\bibitem[Dai et~al.(2021)Dai, Li, Liu, Tong, and Duan]{same_object_reid_1}
Yongxing Dai, Xiaotong Li, Jun Liu, Zekun Tong, and Ling-Yu Duan.
\newblock Generalizable person re-identification with relevance-aware mixture
  of experts.
\newblock In \emph{Proceedings of the IEEE/CVF conference on computer vision
  and pattern recognition}, pages 16145--16154, 2021.

\bibitem[He et~al.(2021)He, Luo, Wang, Wang, Li, and Jiang]{vehicle_reid_2}
Shuting He, Hao Luo, Pichao Wang, Fan Wang, Hao Li, and Wei Jiang.
\newblock Transreid: Transformer-based object re-identification.
\newblock In \emph{Proceedings of the IEEE/CVF international conference on
  computer vision}, pages 15013--15022, 2021.

\bibitem[Hermans et~al.(2017)Hermans, Beyer, and Leibe]{triplet_loss}
Alexander Hermans, Lucas Beyer, and Bastian Leibe.
\newblock In defense of the triplet loss for person re-identification.
\newblock \emph{arXiv preprint arXiv:1703.07737}, 2017.

\bibitem[Hu et~al.(2022)Hu, Shen, Wallis, Allen-Zhu, Li, Wang, Wang, and
  Chen]{hu2022lora}
Edward~J Hu, Yelong Shen, Phillip Wallis, Zeyuan Allen-Zhu, Yuanzhi Li, Shean
  Wang, Lu Wang, and Weizhu Chen.
\newblock {LoRA}: Low-rank adaptation of large language models.
\newblock In \emph{International Conference on Learning Representations}, 2022.

\bibitem[Huang and Liu(2025)]{huang2025vicp}
Zhizhong Huang and Xiaoming Liu.
\newblock Generalizable object re-identification via visual in-context
  prompting, 2025.

\bibitem[Jiao et~al.(2023)Jiao, Liu, Gao, Wu, Lin, Wang, and
  Zhang]{animal_reid_1}
Bingliang Jiao, Lingqiao Liu, Liying Gao, Ruiqi Wu, Guosheng Lin, Peng Wang,
  and Yanning Zhang.
\newblock Toward re-identifying any animal.
\newblock \emph{Advances in Neural Information Processing Systems},
  36:\penalty0 40042--40053, 2023.

\bibitem[Klepachevskyi et~al.(2026{\natexlab{a}})Klepachevskyi, Rambhatla, and
  Chen]{office-reid}
Dmytro Klepachevskyi, Sirisha Rambhatla, and Yuhao Chen.
\newblock Object reid in an office environment: An empirical study.
\newblock \emph{Journal of Computational Vision and Imaging Systems},
  11\penalty0 (1):\penalty0 110–115, 2026{\natexlab{a}}.

\bibitem[Klepachevskyi et~al.(2026{\natexlab{b}})Klepachevskyi, Wong,
  Rambhatla, and Chen]{kitchen-reid}
Dmytro Klepachevskyi, Alexander Wong, Sirisha Rambhatla, and Yuhao Chen.
\newblock Zero-shot object re-identification in egocentric kitchen videos via
  multi-stage sam3 feature fusion, 2026{\natexlab{b}}.

\bibitem[Kotar et~al.(2023)Kotar, Tian, Yu, Yamins, and Wu]{cute_dataset}
Klemen Kotar, Stephen Tian, Hong-Xing Yu, Daniel L.~K. Yamins, and Jiajun Wu.
\newblock Are these the same apple? comparing images based on object
  intrinsics, 2023.

\bibitem[Kumar et~al.(2020)Kumar, Siva, Marchwica, and Wong]{k-recipr-2}
Devinder Kumar, Parthipan Siva, Paul Marchwica, and Alexander Wong.
\newblock Unsupervised domain adaptation in person re-id via k-reciprocal
  clustering and large-scale heterogeneous environment synthesis.
\newblock In \emph{proceedings of the IEEE/CVF Winter Conference on
  Applications of Computer Vision}, pages 2645--2654, 2020.

\bibitem[Li et~al.(2023)Li, Sun, and Li]{clipreid}
Siyuan Li, Li Sun, and Qingli Li.
\newblock {CLIP-ReID}: Exploiting vision-language model for image
  re-identification without concrete text labels.
\newblock In \emph{Proceedings of the AAAI Conference on Artificial
  Intelligence}, pages 1405--1413, 2023.

\bibitem[Liu et~al.(2016)Liu, Liu, Ma, and Fu]{veri776_dataset}
Xinchen Liu, Wu Liu, Huadong Ma, and Huiyuan Fu.
\newblock Large-scale vehicle re-identification in urban surveillance videos.
\newblock In \emph{IEEE International Conference on Multimedia and Expo
  (ICME)}, pages 1--6, 2016.

\bibitem[Luo et~al.(2019)Luo, Gu, Liao, Lai, and Jiang]{person-reid-2}
Hao Luo, Youzhi Gu, Xingyu Liao, Shenqi Lai, and Wei Jiang.
\newblock Bag of tricks and a strong baseline for deep person
  re-identification.
\newblock In \emph{Proceedings of the IEEE/CVF Conference on Computer Vision
  and Pattern Recognition (CVPR) Workshops}, 2019.

\bibitem[Meng et~al.(2020)Meng, Li, Liu, Li, Yang, Zha, Gao, Wang, and
  Huang]{vehicle_reid_3}
Dechao Meng, Liang Li, Xuejing Liu, Yadong Li, Shijie Yang, Zheng-Jun Zha,
  Xingyu Gao, Shuhui Wang, and Qingming Huang.
\newblock Parsing-based view-aware embedding network for vehicle
  re-identification.
\newblock In \emph{Proceedings of the IEEE/CVF conference on computer vision
  and pattern recognition}, pages 7103--7112, 2020.

\bibitem[Ni et~al.(2023)Ni, Li, Gao, Shen, and Song]{PAT_ICCV_2023}
Hao Ni, Yuke Li, Lianli Gao, Heng~Tao Shen, and Jingkuan Song.
\newblock Part-aware transformer for generalizable person re-identification.
\newblock In \emph{Proceedings of the IEEE/CVF international conference on
  computer vision}, pages 11280--11289, 2023.

\bibitem[Oquab et~al.(2023)Oquab, Darcet, Moutakanni, Vo, Szafraniec, Khalidov,
  Fernandez, Haziza, Massa, El-Nouby, et~al.]{dinov2}
Maxime Oquab, Timoth{\'e}e Darcet, Th{\'e}o Moutakanni, Huy Vo, Marc
  Szafraniec, Vasil Khalidov, Pierre Fernandez, Daniel Haziza, Francisco Massa,
  Alaaeldin El-Nouby, et~al.
\newblock Dinov2: Learning robust visual features without supervision.
\newblock \emph{arXiv preprint arXiv:2304.07193}, 2023.

\bibitem[Parham et~al.(2017)Parham, Crall, Stewart, Berger-Wolf, and
  Rubenstein]{gzgc_dataset}
Jason Parham, Jonathan Crall, Charles Stewart, Tanya Berger-Wolf, and Daniel~I
  Rubenstein.
\newblock Animal population censusing at scale with citizen science and
  photographic identification.
\newblock In \emph{AAAI spring symposium-technical report}, 2017.

\bibitem[Quan et~al.(2019)Quan, Dong, Wu, Zhu, and Yang]{person-reid-1}
Ruijie Quan, Xuanyi Dong, Yu Wu, Linchao Zhu, and Yi Yang.
\newblock Auto-reid: Searching for a part-aware convnet for person
  re-identification.
\newblock In \emph{Proceedings of the IEEE/CVF International Conference on
  Computer Vision}, pages 3750--3759, 2019.

\bibitem[Radford et~al.(2021)Radford, Kim, Hallacy, Ramesh, Goh, Agarwal,
  Sastry, Askell, Mishkin, Clark, et~al.]{clip}
Alec Radford, Jong~Wook Kim, Chris Hallacy, Aditya Ramesh, Gabriel Goh,
  Sandhini Agarwal, Girish Sastry, Amanda Askell, Pamela Mishkin, Jack Clark,
  et~al.
\newblock Learning transferable visual models from natural language
  supervision.
\newblock In \emph{Proceedings of the International Conference on Machine
  Learning}, pages 8748--8763, 2021.

\bibitem[Rao et~al.(2022)Rao, Li, and Miao]{k-recipr-3}
Haocong Rao, Yuan Li, and Chunyan Miao.
\newblock Revisiting-reciprocal distance re-ranking for skeleton-based person
  re-identification.
\newblock \emph{IEEE Signal Processing Letters}, 29:\penalty0 2103--2107, 2022.

\bibitem[Sheng et~al.(2023)Sheng, Wang, Chen, Yang, Huang, Shen, and
  Ke]{vehicle_reid_1}
Hao Sheng, Shuai Wang, Haobo Chen, Da Yang, Yang Huang, Jiahao Shen, and Wei
  Ke.
\newblock Discriminative feature learning with co-occurrence attention network
  for vehicle reid.
\newblock \emph{IEEE transactions on circuits and systems for video
  technology}, 34\penalty0 (5):\penalty0 3510--3522, 2023.

\bibitem[Shinoda and Shiohara(2025)]{petface_dataset}
Risa Shinoda and Kaede Shiohara.
\newblock Petface: A large-scale dataset and benchmark for animal
  identification.
\newblock In \emph{European Conference on Computer Vision}, pages 19--36.
  Springer, 2025.

\bibitem[Sim{\'e}oni et~al.(2025)Sim{\'e}oni, Vo, Seitzer, Baldassarre, Oquab,
  Jose, Khalidov, Szafraniec, Yi, Ramamonjisoa, et~al.]{dinov3}
Oriane Sim{\'e}oni, Huy~V Vo, Maximilian Seitzer, Federico Baldassarre, Maxime
  Oquab, Cijo Jose, Vasil Khalidov, Marc Szafraniec, Seungeun Yi, Micha{\"e}l
  Ramamonjisoa, et~al.
\newblock Dinov3.
\newblock \emph{arXiv preprint arXiv:2508.10104}, 2025.

\bibitem[Su et~al.(2025)Su, Shi, Liu, and Liu]{person-reid-3}
Yiyang Su, Yunping Shi, Feng Liu, and Xiaoming Liu.
\newblock Hamobe: Hierarchical and adaptive mixture of biometric experts for
  video-based person reid.
\newblock In \emph{Proceedings of the IEEE/CVF International Conference on
  Computer Vision}, pages 11525--11536, 2025.

\bibitem[Sun et~al.(2020)Sun, Cheng, Zhang, Zhang, Zheng, Wang, and
  Wei]{circle_loss}
Yifan Sun, Changmao Cheng, Yuhan Zhang, Chi Zhang, Liang Zheng, Zhongdao Wang,
  and Yichen Wei.
\newblock Circle loss: A unified perspective of pair similarity optimization.
\newblock In \emph{Proceedings of the IEEE/CVF conference on computer vision
  and pattern recognition}, pages 6398--6407, 2020.

\bibitem[Tschannen et~al.(2025)Tschannen, Gritsenko, Wang, Naeem,
  Alabdulmohsin, Parthasarathy, Evans, Beyer, Xia, Mustafa, et~al.]{siglip2}
Michael Tschannen, Alexey Gritsenko, Xiao Wang, Muhammad~Ferjad Naeem, Ibrahim
  Alabdulmohsin, Nikhil Parthasarathy, Talfan Evans, Lucas Beyer, Ye Xia, Basil
  Mustafa, et~al.
\newblock Siglip 2: Multilingual vision-language encoders with improved
  semantic understanding, localization, and dense features.
\newblock \emph{arXiv preprint arXiv:2502.14786}, 2025.

\bibitem[Wang et~al.(2026)Wang, Pan, and Chen]{rre_reranker}
Yuan-Kai Wang, Tung-Ming Pan, and Tian-You Chen.
\newblock Domain-generalized person re-identification via refined neuron
  dropout and reciprocal-expansion re-ranking.
\newblock \emph{Scientific Reports}, 16\penalty0 (1):\penalty0 2855, 2026.

\bibitem[Wang et~al.(2024)Wang, Wang, Shi, Zhang, Geng, and
  Jiang]{survey_person_vehicle_reid}
Zhaofa Wang, Liyang Wang, Zhiping Shi, Miaomiao Zhang, Qichuan Geng, and Na
  Jiang.
\newblock A survey on person and vehicle re-identification.
\newblock \emph{IET Computer Vision}, 18\penalty0 (8):\penalty0 1235--1268,
  2024.

\bibitem[Wu et~al.(2024)Wu, Zhao, Zhang, and Koh]{animal_reid_2}
Yihao Wu, Di Zhao, Jingfeng Zhang, and Yun~Sing Koh.
\newblock An individual identity-driven framework for animal re-identification.
\newblock \emph{arXiv preprint arXiv:2410.22927}, 2024.

\bibitem[Yang et~al.(2024)Yang, Zhong, Luo, He, Li, and Sebe]{DACS_AAAI_2024}
Fengxiang Yang, Zhun Zhong, Zhiming Luo, Yifan He, Shaozi Li, and Nicu Sebe.
\newblock Diversity-authenticity co-constrained stylization for federated
  domain generalization in person re-identification.
\newblock In \emph{Proceedings of the AAAI conference on artificial
  intelligence}, pages 6477--6485, 2024.

\bibitem[Ye et~al.(2022)Ye, Shen, Lin, Xiang, Shao, and Hoi]{ye2021deep}
Mang Ye, Jianbing Shen, Gaojie Lin, Tao Xiang, Ling Shao, and Steven C.~H. Hoi.
\newblock Deep learning for person re-identification: A survey and outlook.
\newblock \emph{IEEE Transactions on Pattern Analysis and Machine
  Intelligence}, 44\penalty0 (6):\penalty0 2872--2893, 2022.

\bibitem[Zheng et~al.(2015)Zheng, Shen, Tian, Wang, Wang, and
  Tian]{market1501_dataset}
Liang Zheng, Liyue Shen, Lu Tian, Shengjin Wang, Jingdong Wang, and Qi Tian.
\newblock Scalable person re-identification: A benchmark.
\newblock In \emph{Computer Vision, IEEE International Conference on}, 2015.

\bibitem[Zhong et~al.(2017)Zhong, Zheng, Cao, and Li]{k-recipr-1}
Zhun Zhong, Liang Zheng, Donglin Cao, and Shaozi Li.
\newblock Re-ranking person re-identification with k-reciprocal encoding.
\newblock In \emph{Proceedings of the IEEE conference on computer vision and
  pattern recognition}, pages 1318--1327, 2017.

\end{thebibliography}
}
\clearpage
\twocolumn[{\centering{\Large\bf Supplementary Material\par}\vspace{1.5em}}]
\setcounter{figure}{0}\renewcommand{\thefigure}{S\arabic{figure}}\renewcommand{\theHfigure}{S\arabic{figure}}
\setcounter{table}{0}\renewcommand{\thetable}{S\arabic{table}}\renewcommand{\theHtable}{S\arabic{table}}
\renewcommand{\topfraction}{0.92}
\renewcommand{\bottomfraction}{0.9}
\renewcommand{\textfraction}{0.07}
\renewcommand{\floatpagefraction}{0.75}

\section*{A\quad Training Dynamics}
\label{suppl:training}

\begin{figure}[!ht]
  \centering
  \includegraphics[width=\linewidth]{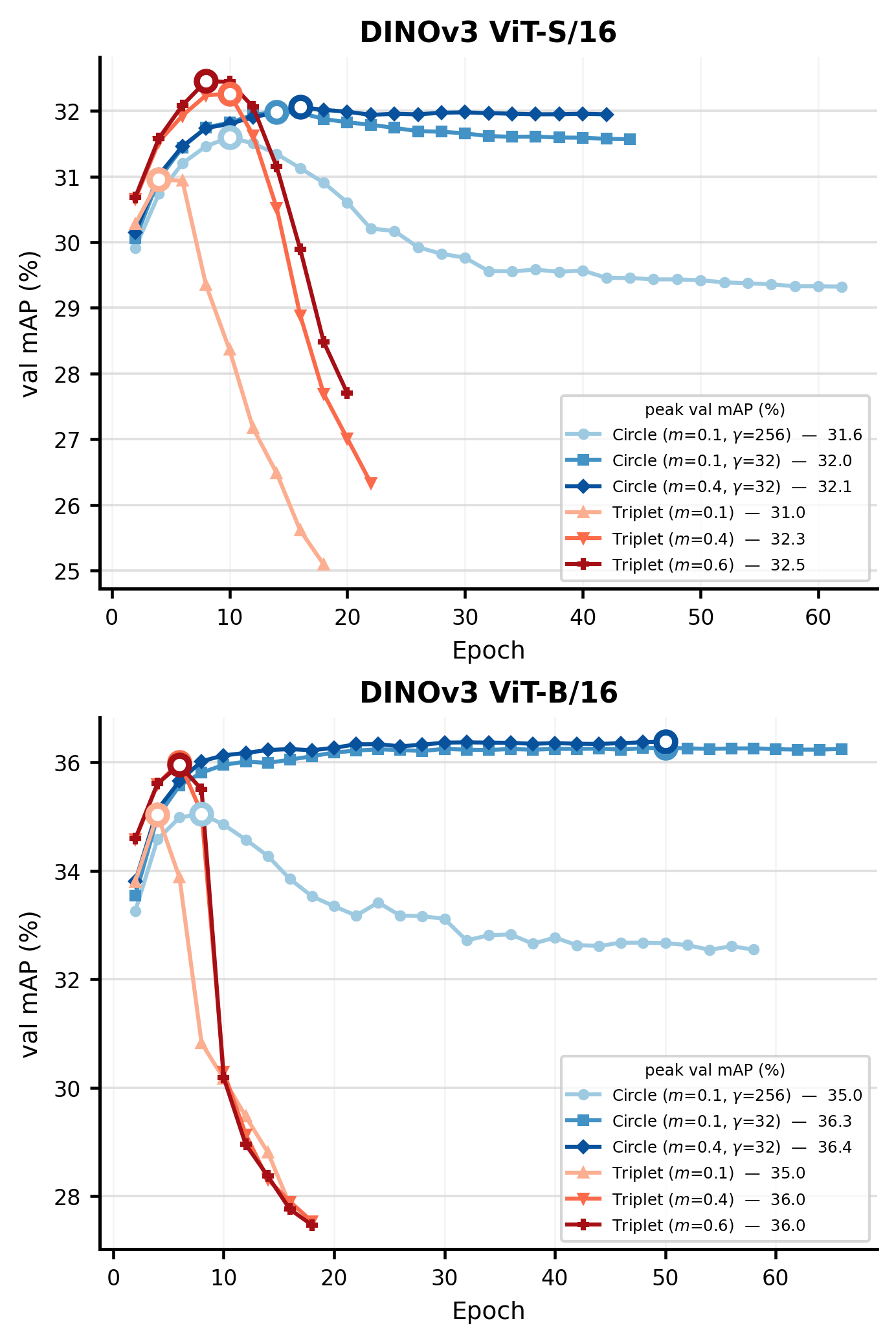}
  \caption{Validation mAP per epoch for all six fine-tuning configurations of DINOv3 ViT-S/16
  (top) and ViT-B/16 (bottom) on the class-disjoint validation split. Hue separates the loss, blue
  for Circle and red for Triplet, and shade separates its margin. The ring marks each run's peak,
  whose value is repeated in the legend. Circle plateaus, while Triplet peaks early and then
  decays.}
  \label{fig:training-curves-s-b}
\end{figure}

\begin{figure}[!ht]
  \centering
  \includegraphics[width=\linewidth]{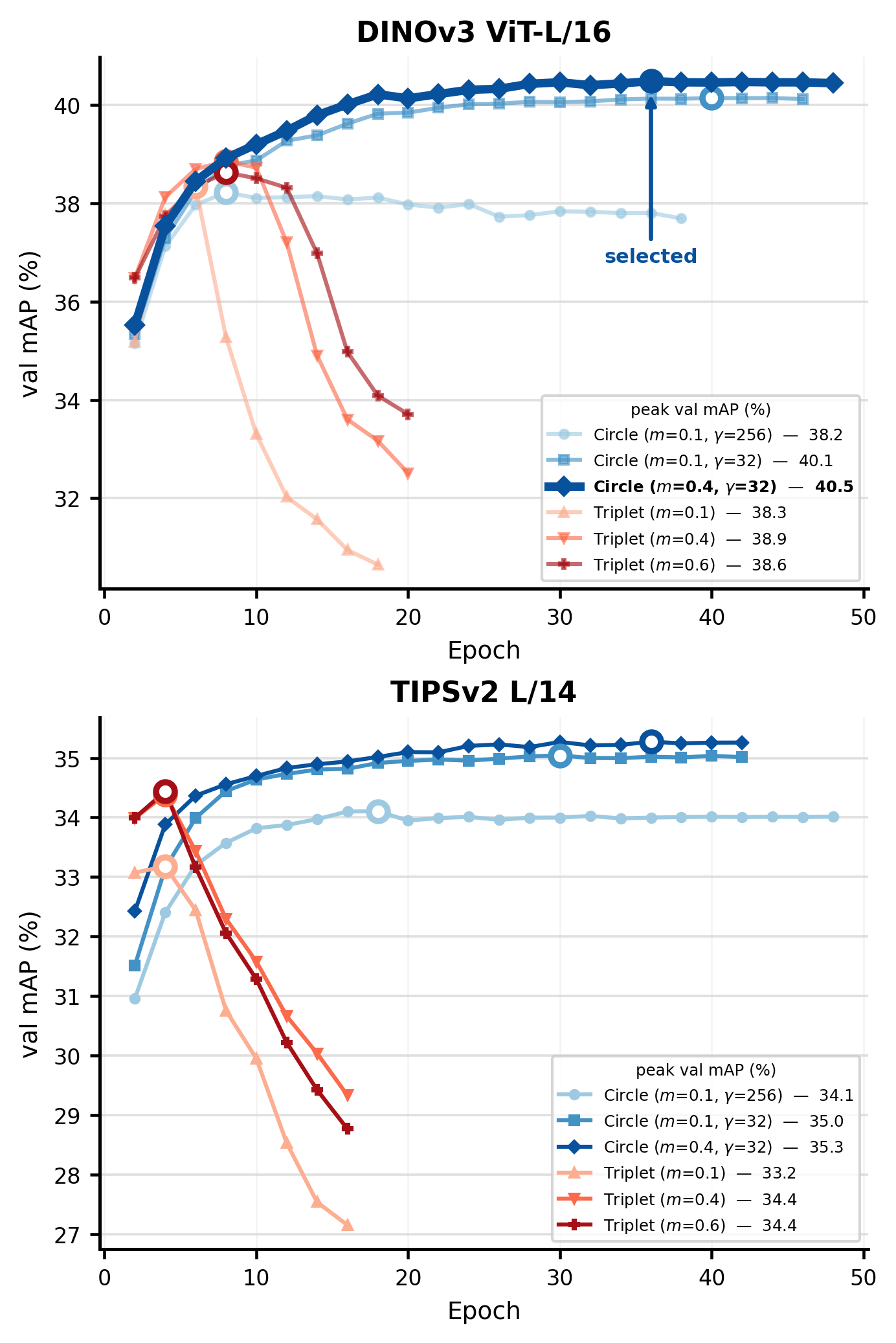}
  \caption{Validation mAP per epoch for all six fine-tuning configurations of DINOv3 ViT-L/16
  (top) and TIPSv2 L/14 (bottom), plotted as in \Cref{fig:training-curves-s-b}. On these larger
  backbones Circle Loss leads at the peak as well as after it. The heavy line marked
  \emph{selected} is Circle at $m{=}0.4$, $\gamma{=}32$ on ViT-L/16, the configuration our method
  ships.}
  \label{fig:training-curves-l-tips}
\end{figure}

Figures~\ref{fig:training-curves-s-b} and~\ref{fig:training-curves-l-tips} show validation mAP per
epoch for every fine-tuning configuration of the four backbones, one panel per backbone. Validation
runs every second epoch. The ring marks each run's peak, which is the checkpoint early stopping
keeps and therefore the one every table reports.

The two losses behave differently, and they do so on all four backbones. Circle Loss rises to a
plateau and stays there. With $\gamma{=}32$ its curve is flat to within $0.4$ mAP for tens of epochs
after the peak, and the largest post-peak drop across all twelve Circle runs is only $2.5$ mAP.
Triplet Loss peaks much earlier, between epochs $4$ and $10$, and then falls away monotonically. By
the time early stopping fires it has given back between $4.8$ and $8.5$ mAP. On DINOv3-B it drops
from $36.0$ to $27.5$. Triplet is therefore not weaker at its best, but it is far less stable, and
the numbers we report for it depend entirely on stopping at the right epoch.

At the peak the two losses are close, and which one wins depends on the backbone. Triplet
($m{=}0.6$) leads on DINOv3-S, $32.5$ against $32.1$ for the best Circle configuration. On DINOv3-B
the gap is only $0.4$ in the other direction, $36.4$ against $36.0$. Circle pulls clear on the two
larger backbones, $40.5$ against $38.9$ on DINOv3-L and $35.3$ against $34.4$ on TIPSv2-L. Inside
the Circle family the ordering never changes. The tighter scale $\gamma{=}32$ beats $\gamma{=}256$
on all four backbones, and the larger margin $m{=}0.4$ beats $m{=}0.1$. The one Circle setting that
also decays after its peak is $\gamma{=}256$, which loses $2.3$ mAP on DINOv3-S and $2.5$ on
DINOv3-B.

\section*{B\quad Implementation Details}
\label{suppl:impl}

Every experiment in this paper uses \emph{one and the same} class-disjoint split, the one of
Table~\ref{tab:datasets} of the main paper. It is built once by the split scripts of our repository, written to disk
as fixed record lists, and read back unchanged by every frozen evaluation, every fine-tuning run,
every RRE search and every figure. This includes the published ReID methods of Table~\ref{tab:main} of the main
paper. PAT, DACS, ADSR, VICP and MGOR were rerun by us on exactly those record lists, with the same
training categories, the same validation categories and the same pooled test galleries, so no
baseline is trained or scored on data that our own method does not also see. No model, no loss and
no re-ranking configuration is ever scored against a split that was regenerated or reshuffled for
it, so all numbers in the paper and in this supplementary material are directly comparable.

Table~\ref{tab:hyperparams} lists the single training configuration shared by \emph{all}
fine-tuned models in our experiments.
All settings are fixed across backbones and losses so that any difference in results comes
solely from the backbone architecture and the metric-learning objective, not from the
optimiser or data pipeline.
All training, embedding extraction, and re-ranking were run on a single NVIDIA RTX PRO 6000
Blackwell GPU (96\,GB).

\begin{table}[h]  %
  \centering
  \caption{Training configuration shared by \emph{all} fine-tuned models. Only the loss and its
  margin change between runs. Metric-learning loss hyperparameters are described in Sec.~\ref{sec:method} of the
  main paper.}
  \label{tab:hyperparams}
  \small
  \setlength{\tabcolsep}{3pt}
  \begin{tabular}{@{}ll@{}}
    \toprule
    Setting & Value \\
    \midrule
    LoRA $r$ / $\alpha$ / dropout & $16$ / $32$ / $0.2$ \\
    LoRA targets           & query, value proj. \\
    Trainable params       & $0.29$--$1.57$\,M ($0.3$--$1.4$\%) \\
    Image size             & $224{\times}224$ \\
    Normalisation          & ImageNet (DINOv3), raw $[0,1]$ (TIPSv2) \\
    Crop / flip            & RandomResizedCrop $(0.7,1.0)$, h-flip $0.5$ \\
    Geometric aug.         & rotation $\pm15^{\circ}$, perspective $0.2$ ($p{=}0.3$) \\
    Photometric aug.       & colour jitter $(.4,.4,.2,.1)$, $p{=}0.8$ \\
    Noise / erasing        & Gaussian $\sigma{=}0.02$, erasing $p{=}0.5$ \\
    Optimiser              & AdamW \\
    Learning rate          & $2{\times}10^{-5}$ \\
    Weight decay           & $0.1$ \\
    LR schedule            & cosine, $T_{\max}{=}40$, floor $10^{-6}$ \\
    Sampler                & category-balanced $P{\times}K$ \\
    $P$ / $K$              & $64$ identities / $4$ images ($16$ for CUTE) \\
    Source weights         & PetFace $.646$, Wildlife $.160$, Market $.107$, \\
                           & ShopID10K $.044$, CUTE $.043$ \\
    Steps per epoch        & $300$ \\
    Epochs                 & $\le 100$ \\
    Validation             & every $2$ epochs, pooled mAP, PetFace-led \\
    Early stopping         & patience $6$, $\Delta\,2{\times}10^{-4}$ \\
    Train / val images     & $79{,}209$ / $109{,}942$ \\
    Seed                   & $42$ \\
    \bottomrule
  \end{tabular}
\end{table}

\section*{C\quad Category-Agnostic or Category-Conditioned?}
\label{suppl:cross-category}

A pooled gallery can be solved in two very different ways. A representation may separate the
semantic categories first and only then tell instances apart inside each one, or it may discriminate
instances directly. The two are indistinguishable from an mAP column, so we measure them.

\begin{figure*}[h]
  \centering
  \includegraphics[width=\linewidth]{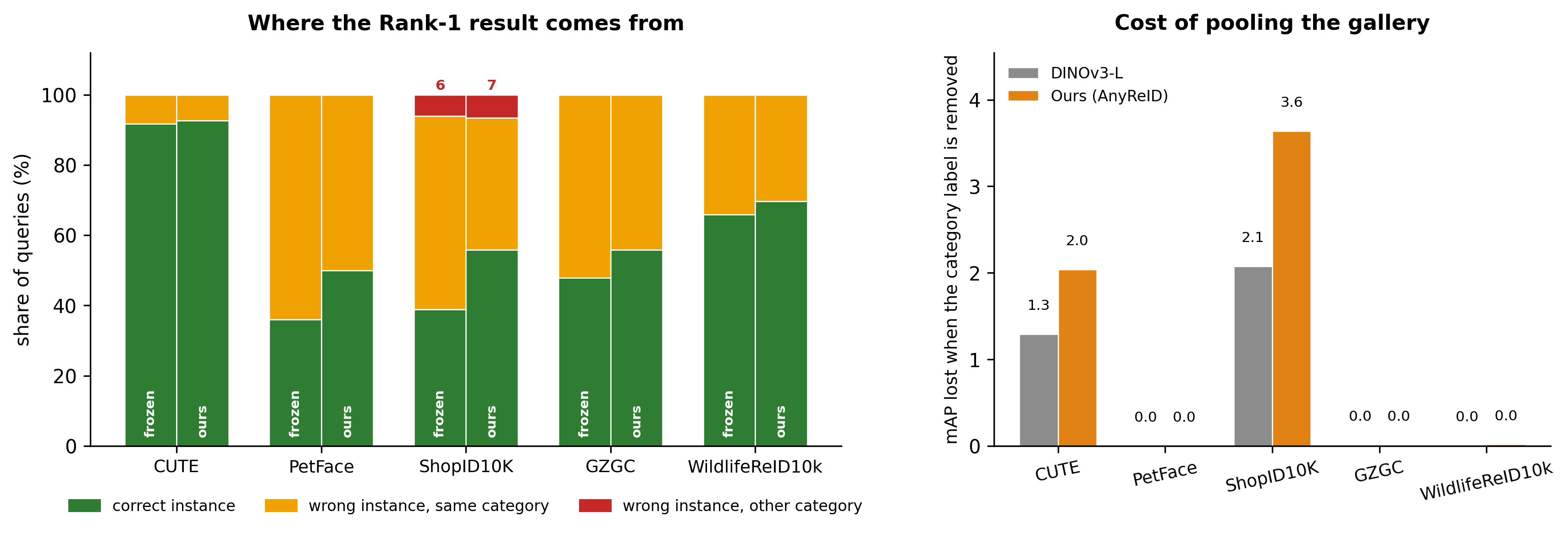}
  \caption{\textbf{What a Rank-1 error is made of}, and what pooling the gallery costs, for the
  frozen DINOv3 ViT-L/16 and for AnyReID. \textcolor{xcatcorrect}{\textbf{Green}} is the correct instance,
  \textcolor{xcatsame}{\textbf{orange}} a wrong instance of the same category,
  \textcolor{xcatcross}{\textbf{red}} a wrong instance of another category. Described in Sec.~C.}
  \label{fig:cross-category}
\end{figure*}

For every query we look at the single Rank-1 result and place it in one of three buckets, the
\textcolor{xcatcorrect}{\textbf{correct instance}}, a
\textcolor{xcatsame}{\textbf{wrong instance of the same category}}, or a
\textcolor{xcatcross}{\textbf{wrong instance of a different category}}. We also re-score the identical rankings with the gallery masked down to
the query's own category, which is the older per-category protocol, and report what removing the
category label costs. \Cref{fig:cross-category} plots both for the frozen backbone and for ours, and
\Cref{tab:cross-category} lists every model. LeopardID2022 is excluded by construction, a
single-category split cannot produce a cross-category error. The pooled columns reproduce Table~\ref{tab:main} of
the main paper exactly.

\textbf{The categories are already solved.} Cross-category Rank-1 errors are at most $0.1\%$ on
CUTE, PetFace, GZGC and WildlifeReID10k, and this holds for the \emph{frozen} backbone as much as
for ours. There is no headroom in category separation, so none of our gain can come from it. What
moves is the same-category bucket. On PetFace our Rank-1 rises from $36.0\%$ to $50.0\%$ while the
cross-category error stays at $0.0\%$ before and after, which means the entire improvement is
instance-level discrimination inside a single species.

\textbf{Removing the category label is cheap.} On PetFace, GZGC and
WildlifeReID10k the pooled and the per-category protocol give the same mAP to the first decimal, so
on those splits our protocol is not harder than the one it replaces, it is only more honest about
what is given at inference. The cost is $1.3$ to $2.0$ mAP on CUTE and $2.1$ to $3.6$ on ShopID10K.
Relative to each model's own score the loss is close to identical, $2.1\%$ against $3.2\%$ on CUTE
and $7.1\%$ against $7.6\%$ on ShopID10K for the frozen backbone and for ours, so we do not claim
that our embedding is more robust to losing the category label. It is better at instances, not more
category-agnostic.

\textbf{ShopID10K is the exception that shows what the protocol is for.} It is the only split whose
categories are genuinely confusable, sixteen product types where a helmet, a hat and a bucket share
a silhouette, and it is the only split with a visible cross-category bucket, $4.8\%$ to $7.3\%$
depending on the backbone. Our model does not shrink that bucket, $6.1\%$ frozen against $6.6\%$
ours, it wins inside the category instead, cutting same-category errors from $55.1\%$ to $37.6\%$.

\begin{table*}[h]
\centering
\caption{\textbf{Cross-category error decomposition} on the five multi-category test splits.
mAP$_{\text{pool}}$ is the protocol of the main paper, mAP$_{\text{cat}}$ restricts the gallery to
the query's category and $\Delta$ is the cost of pooling. The last three columns decompose the
Rank-1 result and sum to $100$. All values are percentages. Described in Sec.~C.}
\label{tab:cross-category}
\scriptsize
\setlength{\tabcolsep}{6pt}
\renewcommand{\arraystretch}{1.02}
\begin{tabular}{@{}ll rrr rrr@{}}
\toprule
\multirow{2}{*}{Dataset} & \multirow{2}{*}{Model}
& \multicolumn{3}{c}{pooled vs.\ per-category mAP}
& \multicolumn{3}{c}{Rank-1 decomposition} \\
\cmidrule(lr){3-5}\cmidrule(lr){6-8}
& & mAP$_{\text{pool}}$ & mAP$_{\text{cat}}$ & $\Delta$
& correct & wrong, same cat.\ & wrong, other cat. \\
\midrule
\midrule
CUTE & TIPSv2-L & 53.4 & 57.5 & 4.0 & 93.3 & 6.7 & 0.0 \\
 & SigLIP\,2-L & 52.4 & 56.8 & 4.5 & 91.1 & 8.9 & 0.0 \\
 & DINOv2-L & 58.4 & 60.3 & 2.0 & 90.4 & 9.5 & 0.1 \\
 & DINOv3-L & 61.1 & 62.4 & 1.3 & 91.8 & 8.2 & 0.1 \\
 & Ours (AnyReID) & 60.2 & 62.3 & 2.0 & 92.6 & 7.3 & 0.0 \\
\midrule
PetFace & TIPSv2-L & 28.2 & 28.2 & 0.0 & 23.7 & 76.3 & 0.0 \\
 & SigLIP\,2-L & 17.2 & 17.2 & 0.0 & 13.3 & 86.6 & 0.1 \\
 & DINOv2-L & 41.0 & 41.0 & 0.0 & 35.6 & 64.4 & 0.0 \\
 & DINOv3-L & 41.3 & 41.3 & 0.0 & 36.0 & 64.0 & 0.0 \\
 & Ours (AnyReID) & 55.4 & 55.4 & 0.0 & 50.0 & 50.0 & 0.0 \\
\midrule
ShopID10K & TIPSv2-L & 38.4 & 40.9 & 2.5 & 50.2 & 44.2 & 5.6 \\
 & SigLIP\,2-L & 42.2 & 44.4 & 2.2 & 52.1 & 43.1 & 4.8 \\
 & DINOv2-L & 24.6 & 26.9 & 2.3 & 37.0 & 55.6 & 7.3 \\
 & DINOv3-L & 27.3 & 29.4 & 2.1 & 38.8 & 55.1 & 6.1 \\
 & Ours (AnyReID) & 44.0 & 47.6 & 3.6 & 55.8 & 37.6 & 6.6 \\
\midrule
GZGC & TIPSv2-L & 21.1 & 21.1 & 0.0 & 43.8 & 56.2 & 0.0 \\
 & SigLIP\,2-L & 15.8 & 15.8 & 0.0 & 32.9 & 67.1 & 0.0 \\
 & DINOv2-L & 17.5 & 17.6 & 0.0 & 39.4 & 60.5 & 0.1 \\
 & DINOv3-L & 23.7 & 23.7 & 0.0 & 47.9 & 52.1 & 0.0 \\
 & Ours (AnyReID) & 28.6 & 28.6 & 0.0 & 55.9 & 44.1 & 0.1 \\
\midrule
WildlifeReID10k & TIPSv2-L & 19.1 & 19.1 & 0.0 & 60.2 & 39.8 & 0.0 \\
 & SigLIP\,2-L & 15.7 & 15.7 & 0.0 & 52.6 & 47.4 & 0.0 \\
 & DINOv2-L & 19.8 & 19.8 & 0.0 & 62.4 & 37.6 & 0.0 \\
 & DINOv3-L & 23.0 & 23.0 & 0.0 & 65.9 & 34.1 & 0.0 \\
 & Ours (AnyReID) & 27.0 & 27.0 & 0.0 & 69.7 & 30.3 & 0.0 \\
\bottomrule
\end{tabular}
\end{table*}

\section*{D\quad Frozen Backbones under the Category-Agnostic Protocol}
\label{suppl:pooled-scales}

Table~\ref{tab:all-scales-pooled} repeats the full-scale frozen sweep of Table~\ref{tab:main} in the main
paper under the \emph{category-agnostic} protocol of Sec.~\ref{sec:experiments} of the main
paper. Each query is ranked against the entire test split of its dataset instead of against its own
category only, so no category label is available at inference and no cross-category distractor is
removed. The upper tier lists the five class-disjoint object datasets. The lower tier adds four
WildlifeReID10k test categories under the same rule, each ranked against that dataset's full
$46{,}646$-image pooled gallery, so a cow query competes with every macaque, seal and fish present.
SealID, PrimFace (macaques only) and AAUZebraFish are single source collections, while Cow pools
seven cattle collections whose identities stay distinct. Overall is the unweighted mean over all
nine columns, as in Table~\ref{tab:ablation-classdisjoint} of the main paper. A \textbf{bold family name} marks the row that also
appears in Table~\ref{tab:main} of the main paper, and the final \textbf{Ours} row repeats our full pipeline,
DINOv3 ViT-L/16 + Circle ($m{=}0.4$, $\gamma{=}32$) with RRE, for reference.

Params is the total loaded parameter count, which for SigLIP~2 and TIPSv2 includes a text tower that
image-only inference never uses. Time is the total embedding time for the $105{,}975$ images of the
five dataset columns on a single NVIDIA RTX PRO 6000 Blackwell GPU, identical images for every
backbone and therefore comparable across rows, and it excludes the WildlifeReID10k tier. The two
person datasets are omitted throughout, since a single-category dataset is unaffected by pooling.

Three observations follow. First, \emph{scale buys very little}. DINOv3 ViT-7B/16 exceeds ViT-B/16
by $0.8$ mAP Overall while using $78{\times}$ the parameters and $28{\times}$ the embedding time.
Inside DINOv2 the largest model is not even the best, with ViT-B/14 at $33.5$ against $32.9$ for
ViT-g/14. Under this protocol the accuracy-per-FLOP optimum sits at B-scale rather than at the
largest variant.

Second, the family ranking is \emph{domain-dependent to the point of reversal}. SigLIP~2 is the
weakest family Overall, yet it is the strongest of all on ShopID10K, at $43.8$ against $28.8$ for
DINOv3-7B, and simultaneously the weakest on PetFace, at $15.9$ against $44.9$. That is a
$2.8{\times}$ gap in both directions, consistent with its web image--text pre-training being
aligned with product photography and misaligned with animal faces. The wildlife tier repeats the
pattern. SigLIP~2 Giant-opt scores $16.9$ on Cow where DINOv3 ViT-S/16 reaches $34.1$, using
$64{\times}$ fewer parameters. A single Overall number therefore hides which backbone a
practitioner should pick.

Third, the wildlife categories are where scale hurts most clearly. Cow falls monotonically with
model size in both DINOv3 and DINOv2, from $34.1$ at ViT-S/16 down to $25.2$ at ViT-7B/16, while
PrimFace moves the other way, from $48.3$ to $62.3$ between ViT-S/16 and ViT-L/16. Since Cow
carries half of the WildlifeReID10k queries, it is what drags the largest backbones down. The best
frozen backbone reaches $37.2$ mAP Overall against $42.8$ for the best fine-tuned model of Table~\ref{tab:ablation-classdisjoint}
in the main paper, so under the category-agnostic protocol fine-tuning buys $5.6$ mAP.

\begin{table*}[h]  %
\centering
\caption{Frozen backbone mAP under the \textbf{category-agnostic} protocol, all scales. Best per
column in \textbf{bold} and second \underline{underlined}, over the frozen rows only. Time is in
seconds. Described in Sec.~D.}
\label{tab:all-scales-pooled}
\scriptsize
\setlength{\tabcolsep}{3pt}
\renewcommand{\arraystretch}{1.05}
\resizebox{\textwidth}{!}{%
\begin{tabular}{@{}lcc*{6}{c}@{}}
\toprule
Method & Venue & Params\,(M)
  & CUTE & PetFace & ShopID10K & GZGC & LeopardID & \\
\midrule
TIPSv2 B/14 & \multirow{4}{*}{CVPR 2026} & 196 & 52.2 & 27.1 & 37.3 & 21.4 & 15.9 & \\
\textbf{TIPSv2 L/14} &  & 488 & 53.4 & 28.2 & 38.4 & 21.1 & 15.8 & \\
TIPSv2 SO400m/14 &  & 862 & 52.0 & 29.5 & 39.7 & 21.7 & 16.1 & \\
TIPSv2 g/14 &  & 1525 & 51.2 & 29.5 & 39.0 & 22.2 & \underline{16.2} & \\
\midrule
SigLIP 2 Base/16 & \multirow{4}{*}{arXiv 2025} & 376 & 56.1 & 20.7 & 37.3 & 17.3 & 14.0 & \\
\textbf{SigLIP 2 L/16} &  & 882 & 52.4 & 17.2 & 42.2 & 15.8 & 13.7 & \\
SigLIP 2 So400m/16 &  & 1137 & 57.0 & 17.4 & \underline{43.6} & 16.7 & 14.0 & \\
SigLIP 2 Giant-opt/16 &  & 1872 & 58.4 & 15.9 & \textbf{43.8} & 15.1 & 14.1 & \\
\midrule
DINOv2 ViT-S/14 & \multirow{4}{*}{TMLR 2024} & 22 & 47.2 & 32.8 & 24.5 & 25.4 & 11.9 & \\
DINOv2 ViT-B/14 &  & 87 & 57.6 & 37.2 & 24.0 & 21.6 & 12.4 & \\
\textbf{DINOv2 ViT-L/14} &  & 304 & 58.4 & 41.0 & 24.6 & 17.5 & 13.0 & \\
DINOv2 ViT-g/14 &  & 1136 & 58.1 & \underline{41.3} & 24.2 & 18.4 & 12.9 & \\
\midrule
DINOv3 ViT-S/16 & \multirow{5}{*}{arXiv 2025} & 22 & 45.7 & 37.9 & 27.0 & \underline{27.2} & 13.5 & \\
DINOv3 ViT-S+/16 &  & 29 & 51.3 & 38.9 & 26.8 & \textbf{27.3} & 13.9 & \\
DINOv3 ViT-B/16 &  & 86 & 60.4 & 41.1 & 27.3 & \textbf{27.3} & 14.5 & \\
\textbf{DINOv3 ViT-L/16} &  & 303 & \underline{61.1} & \underline{41.3} & 27.3 & 23.7 & \textbf{16.5} & \\
DINOv3 ViT-7B/16 &  & 6716 & \textbf{61.5} & \textbf{44.9} & 28.8 & 21.3 & \underline{16.2} & \\
\midrule
\rowcolor{oursblue}
\textbf{Ours} (AnyReID) & -- & 305 & 60.8 & \textbf{55.6} & \textbf{47.3} & \textbf{30.2} & \textbf{17.5} & \\
\midrule[\heavyrulewidth]
Method & & 
  & Cow & SealID & PrimFace & AAUZebraFish & Overall\,mAP & Time\,(s) \\
\midrule
TIPSv2 B/14 & & & 26.5 & 9.3 & 36.3 & 46.6 & \cellcolor{overalllow!31!white}30.3 & 524 \\
\textbf{TIPSv2 L/14} & & & 23.3 & 8.8 & 34.5 & 47.0 & \cellcolor{overalllow!35!white}30.1 & 1154 \\
TIPSv2 SO400m/14 & & & 25.0 & 9.2 & 35.9 & 46.9 & \cellcolor{overalllow!24!white}30.7 & 1354 \\
TIPSv2 g/14 & & & 25.2 & 9.8 & 37.4 & 55.3 & \cellcolor{overalllow!3!white}31.8 & 3058 \\
\midrule
SigLIP 2 Base/16 & & & 20.7 & 8.1 & 34.4 & 52.8 & \cellcolor{overalllow!56!white}29.0 & 646 \\
\textbf{SigLIP 2 L/16} & & & 19.9 & 7.5 & 29.4 & 42.1 & \cellcolor{overalllow!100!white}26.7 & 1509 \\
SigLIP 2 So400m/16 & & & 19.4 & 8.9 & 31.7 & 47.5 & \cellcolor{overalllow!66!white}28.5 & 2272 \\
SigLIP 2 Giant-opt/16 & & & 16.9 & 8.2 & 30.2 & 44.7 & \cellcolor{overalllow!85!white}27.5 & 3057 \\
\midrule
DINOv2 ViT-S/14 & & & 29.6 & 9.4 & 48.6 & 47.1 & \cellcolor{overalllow!24!white}30.7 & 168 \\
DINOv2 ViT-B/14 & & & 26.3 & 8.0 & 55.5 & 58.7 & \cellcolor{overallhigh!30!white}33.5 & 236 \\
\textbf{DINOv2 ViT-L/14} & & & 24.0 & 6.1 & 57.7 & 55.3 & \cellcolor{overallhigh!22!white}33.1 & 504 \\
DINOv2 ViT-g/14 & & & 24.5 & 6.8 & 56.8 & 52.9 & \cellcolor{overallhigh!18!white}32.9 & 1572 \\
\midrule
DINOv3 ViT-S/16 & & & \textbf{34.1} & \underline{10.2} & 48.3 & 54.2 & \cellcolor{overallhigh!22!white}33.1 & 154 \\
DINOv3 ViT-S+/16 & & & \underline{33.0} & 9.9 & 50.7 & 54.3 & \cellcolor{overallhigh!39!white}34.0 & 160 \\
DINOv3 ViT-B/16 & & & 30.8 & 9.6 & 56.0 & 59.8 & \cellcolor{overallhigh!83!white}36.3 & 201 \\
\textbf{DINOv3 ViT-L/16} & & & 26.6 & 9.3 & \textbf{62.3} & \underline{63.0} & \cellcolor{overallhigh!92!white}\underline{36.8} & 404 \\
DINOv3 ViT-7B/16 & & & 25.2 & \textbf{11.8} & \underline{59.0} & \textbf{65.7} & \cellcolor{overallhigh!100!white}\textbf{37.2} & 5583 \\
\midrule
\rowcolor{oursblue}
\textbf{Ours} (AnyReID) & & & \textbf{34.9} & \textbf{15.8} & \textbf{68.8} & \textbf{70.3} & \textbf{44.6} & -- \\
\bottomrule
\end{tabular}%
}
\end{table*}

\section*{E\quad Fine-Tuning Sweep under the Category-Agnostic Protocol}
\label{suppl:pooled-sweep}

Table~\ref{tab:pooled-classdisjoint} scores every Circle and Triplet configuration of the sweep
on all four backbones under the same category-agnostic protocol, so the frozen rows of
Table~\ref{tab:all-scales-pooled} and the fine-tuned rows here are directly comparable. Every query
is ranked against the entire test split of its dataset, with no category label given at inference
and no cross-category distractor removed.

All configurations share one training schedule, identical batch, sampler, source weights and LR
schedule, and model selection runs on the class-disjoint validation split under this same pooled
metric. Fine-tuned entries are scored at $224$px, the frozen TIPSv2 L/14 row at its native $448$px.
The lower tier adds four held-out WildlifeReID-10k categories, each ranked against that dataset's
full $46{,}646$-image gallery. SealID, PrimFace (macaques only) and AAUZebraFish are single source
collections, whereas Cow pools seven cattle collections (Cows2021, MultiCamCows2024, OpenCows2020,
AerialCattle2017, CowDataset, FriesianCattle2017/2015) whose identities stay distinct, so a query
must also be told apart from the cattle of the other six. None of these categories, identities or
collections appear in training or validation. Overall is the unweighted mean over all nine columns,
persons are omitted because a single category leaves pooling identical, and the final \textbf{Ours}
row repeats our full pipeline, DINOv3 ViT-L/16 + Circle ($m{=}0.4$, $\gamma{=}32$) with RRE, for
reference.

\begin{table*}[h]  %
\centering
\caption{\textbf{Category-agnostic} retrieval on the \emph{class-disjoint} protocol, full
fine-tuning sweep. Per backbone block, best per column is \textbf{bold}, second-best
\underline{underlined}. Described in Sec.~E.}
\label{tab:pooled-classdisjoint}
\scriptsize
\setlength{\tabcolsep}{5pt}
\renewcommand{\arraystretch}{0.89}
\begin{tabular}{@{}l*{10}{c}@{}}
\toprule
\multirow{2}{*}{Method}
& \multicolumn{2}{c}{CUTE}
& \multicolumn{2}{c}{PetFace}
& \multicolumn{2}{c}{ShopID10K}
& \multicolumn{2}{c}{GZGC}
& \multicolumn{2}{c}{LeopardID2022} \\
\cmidrule(lr){2-3}\cmidrule(lr){4-5}\cmidrule(lr){6-7}\cmidrule(lr){8-9}\cmidrule(lr){10-11}
& mAP & Top-1 & mAP & Top-1 & mAP & Top-1 & mAP & Top-1 & mAP & Top-1 \\
\midrule
DINOv3 ViT-S/16 \emph{(frozen)}
& 45.7 & 87.6 & 37.9 & 33.1 & 27.0 & 40.8 & 27.2 & 55.3 & 13.5 & 69.7 \\
\quad + Circle ($m{=}0.1$, $\gamma{=}256$)
& 46.1 & \underline{88.5} & 40.9 & 35.9 & 32.9 & 47.6 & 26.0 & 52.6 & \textbf{14.6} & 71.0 \\
\quad + Circle ($m{=}0.1$, $\gamma{=}32$)
& 46.0 & 88.1 & 42.6 & 37.5 & \underline{33.6} & \underline{48.2} & 26.6 & 53.8 & \underline{14.5} & \underline{71.4} \\
\quad + Circle ($m{=}0.4$, $\gamma{=}32$)
& 45.2 & 88.1 & 43.2 & 38.0 & \textbf{34.4} & \textbf{49.0} & 26.8 & 53.9 & 14.4 & 71.2 \\
\quad + Triplet ($m{=}0.1$)
& 45.0 & 88.0 & 40.3 & 35.2 & 30.3 & 44.5 & \underline{28.5} & 56.7 & \underline{14.5} & \textbf{71.5} \\
\quad + Triplet ($m{=}0.4$)
& \underline{47.3} & \textbf{88.6} & \textbf{44.9} & \textbf{39.8} & 31.6 & 46.6 & \textbf{28.7} & \textbf{57.2} & 14.2 & 71.0 \\
\quad + Triplet ($m{=}0.6$)
& \textbf{48.6} & \textbf{88.6} & \underline{44.6} & \underline{39.5} & 31.0 & 45.4 & \textbf{28.7} & \underline{57.0} & 14.2 & 71.0 \\
\midrule
DINOv3 ViT-B/16 \emph{(frozen)}
& 60.4 & 90.9 & 41.1 & 36.0 & 27.3 & 40.7 & 27.3 & 54.8 & \textbf{14.5} & \underline{71.6} \\
\quad + Circle ($m{=}0.1$, $\gamma{=}256$)
& 59.1 & 90.9 & 47.7 & 42.4 & 34.9 & 49.0 & 25.5 & 51.7 & 13.9 & 70.5 \\
\quad + Circle ($m{=}0.1$, $\gamma{=}32$)
& 57.2 & 90.8 & 50.7 & 45.4 & \underline{38.9} & \underline{53.1} & 27.7 & 55.4 & 14.0 & 71.3 \\
\quad + Circle ($m{=}0.4$, $\gamma{=}32$)
& 56.5 & 90.9 & \underline{50.8} & \underline{45.5} & \textbf{39.7} & \textbf{53.9} & 27.9 & 55.7 & 14.2 & \textbf{71.7} \\
\quad + Triplet ($m{=}0.1$)
& 61.1 & 91.1 & 48.4 & 43.1 & 31.4 & 45.1 & \underline{29.6} & 58.8 & \underline{14.4} & \textbf{71.7} \\
\quad + Triplet ($m{=}0.4$)
& \textbf{62.3} & \underline{91.7} & \textbf{51.2} & \textbf{46.0} & 32.0 & 45.7 & 29.5 & \underline{58.9} & 13.8 & 70.5 \\
\quad + Triplet ($m{=}0.6$)
& \underline{62.2} & \textbf{91.8} & \textbf{51.2} & \textbf{46.0} & 31.8 & 45.7 & \textbf{29.7} & \textbf{59.1} & 13.8 & 70.9 \\
\midrule
DINOv3 ViT-L/16 \emph{(frozen)}
& 61.1 & 91.8 & 41.3 & 36.1 & 27.3 & 39.4 & 23.7 & 47.9 & \textbf{16.5} & 74.5 \\
\quad + Circle ($m{=}0.1$, $\gamma{=}256$)
& 61.1 & 91.8 & 53.5 & 48.2 & 35.6 & 48.4 & 26.0 & 51.7 & 16.3 & 74.8 \\
\quad + Circle ($m{=}0.1$, $\gamma{=}32$)
& 59.8 & \underline{92.5} & \underline{55.3} & 50.0 & \underline{43.4} & \textbf{56.5} & 27.9 & 54.5 & \underline{16.4} & \underline{74.9} \\
\quad + Circle ($m{=}0.4$, $\gamma{=}32$)
& 60.2 & \textbf{92.6} & \textbf{55.4} & \underline{50.1} & \textbf{44.0} & \underline{56.4} & \underline{28.6} & \underline{55.9} & \textbf{16.5} & \textbf{75.1} \\
\quad + Triplet ($m{=}0.1$)
& \underline{62.5} & 92.2 & 52.2 & 46.8 & 34.4 & 47.3 & \textbf{28.8} & \textbf{56.9} & 15.9 & 74.0 \\
\quad + Triplet ($m{=}0.4$)
& \textbf{63.0} & 92.2 & \textbf{55.4} & \textbf{50.2} & 35.1 & 48.1 & 27.9 & 55.3 & 14.8 & 72.4 \\
\quad + Triplet ($m{=}0.6$)
& \underline{62.5} & 92.0 & 55.0 & 49.8 & 34.5 & 47.3 & 27.9 & 55.4 & 14.5 & 72.0 \\
\midrule
TIPSv2 L/14 \emph{(frozen, 448px)}
& \textbf{53.4} & \textbf{93.3} & 28.2 & 23.7 & 38.4 & 50.8 & 21.1 & 43.8 & 15.8 & 70.9 \\
\quad + Circle ($m{=}0.1$, $\gamma{=}256$)
& 41.9 & \underline{90.0} & 40.4 & 35.0 & 40.3 & 53.2 & 24.2 & 49.2 & 15.5 & 71.6 \\
\quad + Circle ($m{=}0.1$, $\gamma{=}32$)
& 41.6 & 89.5 & \underline{43.5} & \underline{37.9} & \underline{40.8} & \underline{53.6} & \underline{25.3} & \underline{50.9} & 15.6 & 72.4 \\
\quad + Circle ($m{=}0.4$, $\gamma{=}32$)
& 41.6 & 89.4 & \textbf{43.8} & \textbf{38.1} & \textbf{41.5} & \textbf{54.3} & \textbf{25.6} & \textbf{51.5} & 15.6 & 72.4 \\
\quad + Triplet ($m{=}0.1$)
& 43.1 & 89.7 & 38.5 & 32.9 & 40.5 & 53.2 & 23.8 & 47.9 & \textbf{16.9} & \textbf{73.4} \\
\quad + Triplet ($m{=}0.4$)
& 44.0 & 89.7 & 41.1 & 35.4 & 39.6 & 52.4 & 24.1 & 48.8 & \underline{16.4} & \underline{72.9} \\
\quad + Triplet ($m{=}0.6$)
& \underline{44.5} & 89.8 & 41.1 & 35.4 & 39.4 & 52.2 & 24.1 & 48.9 & 16.3 & 72.6 \\
\midrule
\rowcolor{oursblue}
\textbf{Ours} (AnyReID)
& \textbf{60.8} & \textbf{92.6} & \textbf{55.6} & \textbf{50.2} & \textbf{47.3} & \textbf{56.3} & \textbf{30.2} & \textbf{55.4} & \textbf{17.5} & \textbf{75.0} \\
\midrule[\heavyrulewidth]
\multirow{2}{*}{Method}
& \multicolumn{2}{c}{Cow}
& \multicolumn{2}{c}{SealID}
& \multicolumn{2}{c}{PrimFace}
& \multicolumn{2}{c}{AAUZebraFish}
& \multicolumn{2}{c}{Overall} \\
\cmidrule(lr){2-3}\cmidrule(lr){4-5}\cmidrule(lr){6-7}\cmidrule(lr){8-9}\cmidrule(lr){10-11}
& mAP & Top-1 & mAP & Top-1 & mAP & Top-1 & mAP & Top-1 & mAP & Top-1 \\
\midrule
DINOv3 ViT-S/16 \emph{(frozen)}
& 34.1 & 84.6 & 10.2 & 51.7 & 48.3 & 90.6 & 54.2 & \underline{92.3} & \cellcolor{overalllow!53!white}33.1 & \cellcolor{overalllow!25!white}67.3 \\
\quad + Circle ($m{=}0.1$, $\gamma{=}256$)
& 32.7 & 82.0 & 11.8 & 55.5 & 55.8 & 92.3 & 59.0 & 89.6 & \cellcolor{overalllow!15!white}35.5 & \cellcolor{overalllow!6!white}68.3 \\
\quad + Circle ($m{=}0.1$, $\gamma{=}32$)
& 34.0 & 83.5 & 12.0 & 57.7 & 56.9 & 92.4 & 61.2 & 89.9 & \cellcolor{overalllow!1!white}36.4 & \cellcolor{overallhigh!12!white}69.2 \\
\quad + Circle ($m{=}0.4$, $\gamma{=}32$)
& 34.3 & 83.9 & 12.1 & 58.3 & 57.4 & 92.7 & 62.0 & 90.8 & \cellcolor{overallhigh!2!white}\underline{36.6} & \cellcolor{overallhigh!19!white}69.6 \\
\quad + Triplet ($m{=}0.1$)
& \underline{36.5} & 84.8 & 12.1 & 56.6 & 55.7 & 92.9 & 59.5 & \textbf{92.9} & \cellcolor{overalllow!10!white}35.8 & \cellcolor{overallhigh!12!white}69.2 \\
\quad + Triplet ($m{=}0.4$)
& 36.4 & \underline{85.6} & \underline{12.5} & \underline{59.4} & \textbf{58.1} & \textbf{93.3} & \textbf{63.8} & 91.7 & \cellcolor{overallhigh!17!white}\textbf{37.5} & \cellcolor{overallhigh!35!white}\textbf{70.4} \\
\quad + Triplet ($m{=}0.6$)
& \textbf{36.8} & \textbf{85.9} & \textbf{12.7} & \textbf{59.5} & \underline{57.7} & \underline{93.2} & \underline{63.6} & 91.1 & \cellcolor{overallhigh!17!white}\textbf{37.5} & \cellcolor{overallhigh!29!white}\underline{70.1} \\
\midrule
DINOv3 ViT-B/16 \emph{(frozen)}
& 30.8 & 81.4 & 9.6 & 46.1 & 56.0 & 92.8 & 59.8 & 91.1 & \cellcolor{overalllow!2!white}36.3 & \cellcolor{overalllow!25!white}67.3 \\
\quad + Circle ($m{=}0.1$, $\gamma{=}256$)
& 31.4 & 80.9 & 11.3 & 55.1 & 61.2 & 94.3 & 57.2 & 92.9 & \cellcolor{overallhigh!24!white}38.0 & \cellcolor{overallhigh!21!white}69.7 \\
\quad + Circle ($m{=}0.1$, $\gamma{=}32$)
& 33.7 & 82.6 & \underline{12.6} & \underline{57.4} & 61.6 & \textbf{95.0} & \underline{62.7} & \textbf{94.3} & \cellcolor{overallhigh!54!white}\underline{39.9} & \cellcolor{overallhigh!60!white}\underline{71.7} \\
\quad + Circle ($m{=}0.4$, $\gamma{=}32$)
& 33.8 & 82.5 & \textbf{12.7} & \textbf{58.2} & \underline{61.7} & \underline{94.8} & \textbf{63.2} & \textbf{94.3} & \cellcolor{overallhigh!57!white}\textbf{40.1} & \cellcolor{overallhigh!63!white}\textbf{71.9} \\
\quad + Triplet ($m{=}0.1$)
& \textbf{34.6} & \textbf{83.6} & 11.3 & 55.6 & 61.3 & 93.9 & 61.0 & 92.6 & \cellcolor{overallhigh!43!white}39.2 & \cellcolor{overallhigh!38!white}70.6 \\
\quad + Triplet ($m{=}0.4$)
& 33.9 & \textbf{83.6} & 10.8 & 54.0 & \textbf{61.8} & 94.7 & 62.6 & \underline{93.8} & \cellcolor{overallhigh!53!white}39.8 & \cellcolor{overallhigh!46!white}71.0 \\
\quad + Triplet ($m{=}0.6$)
& \underline{34.0} & \underline{83.4} & 11.1 & 54.9 & \underline{61.7} & 94.4 & \textbf{63.2} & \underline{93.8} & \cellcolor{overallhigh!53!white}39.8 & \cellcolor{overallhigh!48!white}71.1 \\
\midrule
DINOv3 ViT-L/16 \emph{(frozen)}
& 26.6 & 77.4 & 9.3 & 47.3 & 62.3 & 94.1 & 63.0 & 92.6 & \cellcolor{overallhigh!6!white}36.8 & \cellcolor{overalllow!35!white}66.8 \\
\quad + Circle ($m{=}0.1$, $\gamma{=}256$)
& 30.6 & 79.7 & 12.4 & 59.0 & 65.9 & 94.0 & 67.0 & \textbf{95.8} & \cellcolor{overallhigh!70!white}40.9 & \cellcolor{overallhigh!56!white}71.5 \\
\quad + Circle ($m{=}0.1$, $\gamma{=}32$)
& \underline{32.7} & \textbf{81.4} & \underline{13.6} & \underline{62.9} & \underline{66.5} & 94.1 & 66.4 & \textbf{95.8} & \cellcolor{overallhigh!95!white}\underline{42.5} & \cellcolor{overallhigh!96!white}\underline{73.6} \\
\quad + Circle ($m{=}0.4$, $\gamma{=}32$)
& \textbf{33.1} & \underline{81.3} & \textbf{13.7} & \textbf{63.0} & 66.3 & \textbf{94.3} & 66.9 & \textbf{95.8} & \cellcolor{overallhigh!100!white}\textbf{42.8} & \cellcolor{overallhigh!100!white}\textbf{73.8} \\
\quad + Triplet ($m{=}0.1$)
& 31.2 & 80.6 & 8.2 & 48.7 & 66.1 & \underline{94.2} & \textbf{67.7} & \underline{93.5} & \cellcolor{overallhigh!69!white}40.8 & \cellcolor{overallhigh!37!white}70.5 \\
\quad + Triplet ($m{=}0.4$)
& 28.7 & 79.1 & 7.6 & 46.8 & \textbf{66.8} & 94.1 & \textbf{67.7} & 92.9 & \cellcolor{overallhigh!69!white}40.8 & \cellcolor{overallhigh!29!white}70.1 \\
\quad + Triplet ($m{=}0.6$)
& 27.9 & 78.2 & 7.5 & 45.5 & 66.4 & \underline{94.2} & \underline{67.6} & \underline{93.5} & \cellcolor{overallhigh!62!white}40.4 & \cellcolor{overallhigh!23!white}69.8 \\
\midrule
TIPSv2 L/14 \emph{(frozen, 448px)}
& 23.3 & 72.2 & 8.8 & 45.6 & 34.5 & 82.6 & 47.0 & 87.8 & \cellcolor{overalllow!100!white}30.1 & \cellcolor{overalllow!100!white}63.4 \\
\quad + Circle ($m{=}0.1$, $\gamma{=}256$)
& 24.7 & 71.9 & 9.2 & 47.5 & 46.9 & 88.6 & 49.1 & 89.3 & \cellcolor{overalllow!62!white}32.5 & \cellcolor{overalllow!44!white}66.3 \\
\quad + Circle ($m{=}0.1$, $\gamma{=}32$)
& \underline{27.7} & \underline{75.2} & \underline{10.0} & 49.4 & \underline{48.8} & 89.1 & 53.5 & \underline{90.8} & \cellcolor{overalllow!37!white}\underline{34.1} & \cellcolor{overalllow!19!white}\underline{67.6} \\
\quad + Circle ($m{=}0.4$, $\gamma{=}32$)
& \textbf{29.0} & \textbf{76.9} & \textbf{10.3} & \underline{51.2} & \textbf{50.2} & 89.8 & 54.3 & 90.2 & \cellcolor{overalllow!28!white}\textbf{34.7} & \cellcolor{overalllow!8!white}\textbf{68.2} \\
\quad + Triplet ($m{=}0.1$)
& 26.6 & 74.9 & \underline{10.0} & \textbf{53.0} & 45.9 & 89.5 & 53.9 & 90.2 & \cellcolor{overalllow!50!white}33.3 & \cellcolor{overalllow!27!white}67.2 \\
\quad + Triplet ($m{=}0.4$)
& 25.0 & 73.3 & 9.1 & 47.9 & 47.5 & \underline{90.0} & \underline{54.6} & \underline{90.8} & \cellcolor{overalllow!46!white}33.5 & \cellcolor{overalllow!35!white}66.8 \\
\quad + Triplet ($m{=}0.6$)
& 24.7 & 73.2 & 8.7 & 46.9 & 48.0 & \textbf{90.2} & \textbf{55.0} & \textbf{91.4} & \cellcolor{overalllow!46!white}33.5 & \cellcolor{overalllow!37!white}66.7 \\
\midrule
\rowcolor{oursblue}
\textbf{Ours} (AnyReID)
& \textbf{34.9} & \textbf{81.2} & \textbf{15.8} & \textbf{62.8} & \textbf{68.8} & \textbf{93.8} & \textbf{70.3} & \textbf{95.5} & \textbf{44.6} & \textbf{73.6} \\
\bottomrule
\end{tabular}
\end{table*}

\section*{F\quad RRE on Frozen Backbones}
\label{suppl:scales}

Table~\ref{tab:rre-frozen} reports RRE re-ranking on the frozen backbones, one L-scale
representative per family, under the same category-agnostic protocol as the rest of the paper.
Comparing its Overall column against Table~\ref{tab:rre-stage2} isolates what re-ranking adds on top of a raw
backbone rather than on top of a fine-tuned one.
$T$ is the number of recursive reciprocal-expansion passes, so $T{=}1$ is plain $k$-reciprocal
re-ranking. A \emph{single} shared $(k_1,k_2,\lambda,T)$ is used across all five datasets, never one
per dataset, and it is chosen on the class-disjoint \emph{validation} split alone. For each backbone
we show the no-rerank base, then ``best'', the top-ranked validation configuration, and
top-5\,/\,10\,/\,20, the \emph{worst} configurations still inside those validation ranks, so the
spread between them measures how sensitive the method is to that choice. The lower tier applies that
same frozen configuration to four held-out WildlifeReID-10k categories, each ranked against that
dataset's full $46{,}646$-image pooled gallery. They took no part in the selection. Overall is the
unweighted mean over all nine columns, and the final \textbf{Ours} row repeats our full pipeline,
DINOv3 ViT-L/16 + Circle ($m{=}0.4$, $\gamma{=}32$) with RRE, for reference.

\textbf{How the shared configuration is found.} The search is two-stage and inductive over a
$9{\times}7{\times}7{\times}8{=}3528$ grid. Stage~1 scores every candidate on fixed
instance-balanced sub-splits ($\sim$8k images) of the validation galleries by the mean of mAP and
Top-1 and keeps the top configurations. Stage~2 re-selects the single best of these on the full
validation galleries by the same criterion, so no test label enters the selection at any point. The
per-column effect on the test split is uniform rather than concentrated, $+1.8$ mAP on Cow, $+2.1$
on SealID and $+3.4$ on AAUZebraFish for DINOv3-L.

\begin{table*}[h]  %
\centering
\caption{\textbf{RRE re-ranking on frozen backbones}, one L-scale representative per family, under
the category-agnostic pooled protocol. Within each backbone block, best per column is in
\textbf{bold} and second-best is \underline{underlined}. Described in Sec.~F.}
\label{tab:rre-frozen}
\scriptsize
\setlength{\tabcolsep}{4pt}
\renewcommand{\arraystretch}{0.92}
\begin{tabular}{@{}l cccc *{10}{c}@{}}
\toprule
\multirow{2}{*}{Method} & \multirow{2}{*}{$k_1$} & \multirow{2}{*}{$k_2$} & \multirow{2}{*}{$\lambda$} & \multirow{2}{*}{$T$}
& \multicolumn{2}{c}{CUTE}
& \multicolumn{2}{c}{PetFace}
& \multicolumn{2}{c}{ShopID10K}
& \multicolumn{2}{c}{GZGC}
& \multicolumn{2}{c}{LeopardID2022} \\
\cmidrule(lr){6-7}\cmidrule(lr){8-9}\cmidrule(lr){10-11}\cmidrule(lr){12-13}\cmidrule(lr){14-15}
& & & & & mAP & Top-1 & mAP & Top-1 & mAP & Top-1 & mAP & Top-1 & mAP & Top-1 \\
\midrule
DINOv2 ViT-L/14 \emph{(frozen)}
& -- & -- & -- & -- & 58.4 & \textbf{90.4} & \underline{41.0} & \underline{35.7} & 24.6 & \underline{37.6} & 17.5 & \textbf{39.4} & 13.0 & \textbf{68.0} \\
\quad + RRE (best)
& 7 & 2 & 0.7 & 1 & \underline{58.8} & \underline{90.2} & \textbf{41.2} & \textbf{35.8} & \underline{25.3} & \underline{37.6} & \textbf{18.4} & 38.9 & \textbf{13.5} & 67.6 \\
\quad + RRE (top-5)
& 7 & 2 & 0.6 & 1 & \underline{58.8} & \underline{90.2} & \underline{41.0} & \textbf{35.8} & \underline{25.3} & 37.5 & \textbf{18.4} & 38.8 & \textbf{13.5} & 67.5 \\
\quad + RRE (top-10)
& 3 & 2 & 0.5 & 1 & 58.5 & \underline{90.2} & \textbf{41.2} & \underline{35.7} & \textbf{25.5} & \textbf{37.7} & \textbf{18.4} & \underline{39.3} & \underline{13.2} & \underline{67.9} \\
\quad + RRE (top-20)
& 7 & 2 & 0.2 & 1 & \textbf{58.9} & \underline{90.2} & 40.6 & 35.5 & 25.2 & 37.2 & \underline{18.3} & 38.7 & \textbf{13.5} & 67.4 \\
\midrule
DINOv3 ViT-L/16 \emph{(frozen)}
& -- & -- & -- & -- & 61.1 & \textbf{91.8} & 41.3 & \underline{36.1} & 27.3 & \textbf{39.4} & 23.7 & \textbf{47.9} & 16.5 & \textbf{74.5} \\
\quad + RRE (best)
& 5 & 2 & 0.6 & 1 & \textbf{61.4} & 91.6 & \underline{41.7} & \textbf{36.2} & \underline{28.1} & 39.2 & \textbf{24.9} & 47.6 & \textbf{16.9} & 74.2 \\
\quad + RRE (top-5)
& 3 & 2 & 0.7 & 1 & \underline{61.3} & \underline{91.7} & \textbf{41.9} & \textbf{36.2} & \underline{28.1} & \underline{39.3} & \underline{24.7} & \underline{47.7} & \underline{16.7} & \underline{74.4} \\
\quad + RRE (top-10)
& 3 & 2 & 0.2 & 1 & \underline{61.3} & 91.6 & 41.6 & \underline{36.1} & \textbf{28.2} & \underline{39.3} & \underline{24.7} & \underline{47.7} & \underline{16.7} & 74.3 \\
\quad + RRE (top-20)
& 5 & 2 & 0.7 & 6 & \underline{61.3} & 91.6 & 40.6 & 35.5 & 28.0 & 39.2 & 24.4 & 46.9 & \underline{16.7} & 74.0 \\
\midrule
SigLIP 2 L/16 \emph{(frozen)}
& -- & -- & -- & -- & 52.4 & \textbf{91.1} & \textbf{17.2} & \textbf{13.3} & 42.2 & \textbf{52.7} & 15.8 & \textbf{32.9} & 13.7 & \textbf{65.0} \\
\quad + RRE (best)
& 5 & 2 & 0.7 & 1 & \textbf{52.7} & 90.9 & \underline{16.9} & \textbf{13.3} & 44.4 & \underline{52.6} & \textbf{16.2} & \underline{32.8} & \underline{14.0} & 64.7 \\
\quad + RRE (top-5)
& 3 & 3 & 0.7 & 1 & \textbf{52.7} & 90.5 & \underline{16.9} & \textbf{13.3} & \underline{44.5} & 52.1 & \underline{16.1} & 32.1 & \textbf{14.1} & 64.6 \\
\quad + RRE (top-10)
& 3 & 2 & 0.1 & 1 & \underline{52.6} & \underline{91.0} & \underline{16.9} & \textbf{13.3} & 44.4 & 52.4 & \underline{16.1} & \textbf{32.9} & 13.9 & \underline{64.9} \\
\quad + RRE (top-20)
& 5 & 3 & 0.7 & 3 & \underline{52.6} & 90.3 & 15.7 & \underline{11.9} & \textbf{44.6} & 51.7 & 15.8 & 31.0 & 13.9 & 63.4 \\
\midrule
TIPSv2 L/14 \emph{(frozen)}
& -- & -- & -- & -- & 53.4 & \textbf{93.3} & \textbf{28.2} & \textbf{23.7} & 38.4 & \textbf{50.8} & 21.1 & \textbf{43.8} & 15.8 & \textbf{70.9} \\
\quad + RRE (best)
& 3 & 2 & 0.7 & 1 & \underline{53.6} & \textbf{93.3} & \underline{28.0} & \textbf{23.7} & \textbf{40.3} & \textbf{50.8} & \textbf{21.5} & \underline{43.2} & \underline{16.0} & 70.7 \\
\quad + RRE (top-5)
& 3 & 2 & 0.5 & 1 & \underline{53.6} & \textbf{93.3} & \underline{28.0} & \textbf{23.7} & \textbf{40.3} & \textbf{50.8} & \textbf{21.5} & \underline{43.2} & \underline{16.0} & \underline{70.8} \\
\quad + RRE (top-10)
& 5 & 2 & 0.5 & 1 & \textbf{53.8} & \underline{93.1} & 27.7 & \underline{23.6} & \textbf{40.3} & \underline{50.6} & \underline{21.3} & 43.0 & \textbf{16.2} & 70.6 \\
\quad + RRE (top-20)
& 3 & 2 & 0.7 & 5 & 53.5 & \textbf{93.3} & 27.4 & 23.1 & \underline{39.8} & 50.5 & 21.2 & 42.7 & 15.9 & 70.6 \\
\midrule
\rowcolor{oursblue}
\textbf{Ours} (AnyReID)
& 7 & 2 & 0.5 & 1 & \textbf{60.8} & \textbf{92.6} & \textbf{55.6} & \textbf{50.2} & \textbf{47.3} & \textbf{56.3} & \textbf{30.2} & \textbf{55.4} & \textbf{17.5} & \textbf{75.0} \\
\midrule[\heavyrulewidth]
\multirow{2}{*}{Method} & & & &
& \multicolumn{2}{c}{Cow}
& \multicolumn{2}{c}{SealID}
& \multicolumn{2}{c}{PrimFace}
& \multicolumn{2}{c}{AAUZebraFish}
& \multicolumn{2}{c}{Overall} \\
\cmidrule(lr){6-7}\cmidrule(lr){8-9}\cmidrule(lr){10-11}\cmidrule(lr){12-13}\cmidrule(lr){14-15}
& & & & & mAP & Top-1 & mAP & Top-1 & mAP & Top-1 & mAP & Top-1 & mAP & Top-1 \\
\midrule
DINOv2 ViT-L/14 \emph{(frozen)}
&  &  &  &  & 24.0 & \textbf{76.3} & 6.1 & \textbf{32.0} & 57.7 & \textbf{94.0} & 55.3 & \textbf{91.1} & \cellcolor{overallhigh!16!white}33.1 & \cellcolor{overallhigh!29!white}\textbf{62.7} \\
\quad + RRE (best)
&  &  &  &  & 25.2 & \underline{76.2} & \textbf{6.3} & \textbf{32.0} & 61.2 & 93.5 & 59.2 & \underline{90.2} & \cellcolor{overallhigh!40!white}\textbf{34.4} & \cellcolor{overallhigh!25!white}62.5 \\
\quad + RRE (top-5)
&  &  &  &  & \underline{25.3} & \underline{76.2} & \textbf{6.3} & \underline{31.8} & \underline{61.6} & 93.5 & \underline{59.5} & \underline{90.2} & \cellcolor{overallhigh!40!white}\textbf{34.4} & \cellcolor{overallhigh!23!white}62.4 \\
\quad + RRE (top-10)
&  &  &  &  & 24.5 & \underline{76.2} & \underline{6.2} & 31.4 & 58.9 & \underline{93.9} & 56.3 & \textbf{91.1} & \cellcolor{overallhigh!25!white}\underline{33.6} & \cellcolor{overallhigh!27!white}\underline{62.6} \\
\quad + RRE (top-20)
&  &  &  &  & \textbf{25.6} & 75.9 & \underline{6.2} & 31.3 & \textbf{62.0} & 93.5 & \textbf{59.6} & \underline{90.2} & \cellcolor{overallhigh!40!white}\textbf{34.4} & \cellcolor{overallhigh!20!white}62.2 \\
\midrule
DINOv3 ViT-L/16 \emph{(frozen)}
&  &  &  &  & 26.6 & \textbf{77.4} & 9.3 & \textbf{47.3} & 62.3 & \textbf{94.1} & 63.0 & \textbf{92.6} & \cellcolor{overallhigh!84!white}36.8 & \cellcolor{overallhigh!100!white}\textbf{66.8} \\
\quad + RRE (best)
&  &  &  &  & \textbf{27.7} & \underline{77.3} & \textbf{10.0} & 46.5 & \textbf{64.2} & \underline{94.0} & \textbf{64.8} & \textbf{92.6} & \cellcolor{overallhigh!100!white}\textbf{37.7} & \cellcolor{overallhigh!97!white}66.6 \\
\quad + RRE (top-5)
&  &  &  &  & \underline{27.2} & \textbf{77.4} & \underline{9.7} & \underline{47.2} & 63.0 & \underline{94.0} & \underline{63.8} & \textbf{92.6} & \cellcolor{overallhigh!95!white}\underline{37.4} & \cellcolor{overallhigh!98!white}\underline{66.7} \\
\quad + RRE (top-10)
&  &  &  &  & \underline{27.2} & \textbf{77.4} & 9.6 & 47.1 & 63.0 & \underline{94.0} & \underline{63.8} & \textbf{92.6} & \cellcolor{overallhigh!95!white}\underline{37.4} & \cellcolor{overallhigh!98!white}\underline{66.7} \\
\quad + RRE (top-20)
&  &  &  &  & 27.1 & 76.3 & 9.5 & 45.1 & \underline{63.1} & \underline{94.0} & 63.5 & \textbf{92.6} & \cellcolor{overallhigh!89!white}37.1 & \cellcolor{overallhigh!88!white}66.1 \\
\midrule
SigLIP 2 L/16 \emph{(frozen)}
&  &  &  &  & 19.9 & \textbf{67.3} & 7.5 & \textbf{38.4} & 29.4 & 72.4 & 42.1 & \textbf{83.9} & \cellcolor{overalllow!100!white}26.7 & \cellcolor{overalllow!63!white}\textbf{57.4} \\
\quad + RRE (best)
&  &  &  &  & \textbf{20.8} & 67.0 & \textbf{7.8} & 37.7 & \underline{30.8} & 71.4 & \textbf{44.1} & \underline{83.3} & \cellcolor{overalllow!85!white}\textbf{27.5} & \cellcolor{overalllow!69!white}\underline{57.1} \\
\quad + RRE (top-5)
&  &  &  &  & \underline{20.7} & \underline{67.2} & \textbf{7.8} & 36.8 & \textbf{31.2} & \underline{72.6} & \underline{43.9} & 83.0 & \cellcolor{overalllow!85!white}\textbf{27.5} & \cellcolor{overalllow!72!white}56.9 \\
\quad + RRE (top-10)
&  &  &  &  & 20.4 & \underline{67.2} & \underline{7.7} & \underline{37.8} & 30.3 & \textbf{72.7} & 43.0 & \textbf{83.9} & \cellcolor{overalllow!89!white}\underline{27.3} & \cellcolor{overalllow!63!white}\textbf{57.4} \\
\quad + RRE (top-20)
&  &  &  &  & 20.5 & 66.2 & \underline{7.7} & 33.5 & 30.4 & 69.8 & 42.5 & 79.8 & \cellcolor{overalllow!93!white}27.1 & \cellcolor{overalllow!100!white}55.3 \\
\midrule
TIPSv2 L/14 \emph{(frozen)}
&  &  &  &  & 23.3 & \textbf{72.2} & 8.8 & \textbf{45.6} & 34.5 & \textbf{82.6} & 47.0 & \textbf{87.8} & \cellcolor{overalllow!38!white}30.1 & \cellcolor{overallhigh!41!white}\textbf{63.4} \\
\quad + RRE (best)
&  &  &  &  & \underline{23.7} & \underline{72.1} & \underline{9.0} & 45.4 & \underline{36.0} & \underline{82.4} & \underline{47.7} & \textbf{87.8} & \cellcolor{overalllow!27!white}\underline{30.7} & \cellcolor{overallhigh!39!white}\underline{63.3} \\
\quad + RRE (top-5)
&  &  &  &  & \underline{23.7} & \underline{72.1} & \underline{9.0} & 45.4 & \underline{36.0} & \underline{82.4} & \underline{47.7} & \textbf{87.8} & \cellcolor{overalllow!29!white}30.6 & \cellcolor{overallhigh!39!white}\underline{63.3} \\
\quad + RRE (top-10)
&  &  &  &  & \textbf{24.0} & 71.9 & \textbf{9.1} & \underline{45.5} & \textbf{37.4} & 82.2 & \textbf{48.9} & \underline{87.5} & \cellcolor{overalllow!22!white}\textbf{31.0} & \cellcolor{overallhigh!36!white}63.1 \\
\quad + RRE (top-20)
&  &  &  &  & 23.4 & 71.5 & 8.9 & 45.0 & 35.3 & 82.0 & 47.2 & 86.6 & \cellcolor{overalllow!35!white}30.3 & \cellcolor{overallhigh!30!white}62.8 \\
\midrule
\rowcolor{oursblue}
\textbf{Ours} (AnyReID)
&  &  &  &  & \textbf{34.9} & \textbf{81.2} & \textbf{15.8} & \textbf{62.8} & \textbf{68.8} & \textbf{93.8} & \textbf{70.3} & \textbf{95.5} & \textbf{44.6} & \textbf{73.6} \\
\bottomrule
\end{tabular}
\end{table*}

\section*{G\quad RRE Robustness Analysis}
\label{suppl:rre}

Table~\ref{tab:rre-stage2} reports RRE re-ranking on the fine-tuned checkpoints, the best
configuration of each backbone family, under the category-agnostic pooled protocol used throughout
the main paper. One shared $(k_1,k_2,\lambda,T)$ is used across all five datasets and is chosen on
the class-disjoint \emph{validation} split alone, never per dataset and never on test, then frozen
and applied once to test. For each backbone we show the no-rerank base, then ``best'', the
top-ranked validation configuration, and top-5\,/\,10\,/\,20, the \emph{worst} configurations still
inside those validation ranks, so their spread measures sensitivity to that choice. $T{=}1$ is plain
$k$-reciprocal re-ranking.

The lower tier applies the same frozen configuration to four held-out WildlifeReID-10k categories,
each ranked against that dataset's full $46{,}646$-image pooled gallery. They are post-hoc test-only
evaluations that took no part in the selection. Overall is the unweighted mean over all nine
columns, and the final \textbf{Ours} row repeats our full pipeline, DINOv3 ViT-L/16 + Circle
($m{=}0.4$, $\gamma{=}32$) with RRE, for reference.
The band from top-20 to best is narrow on every backbone, so the chosen hyperparameters are not an
outlier of the search, and re-ranking improves Overall mAP on all four fine-tuned models.

\begin{figure}[!t]
  \centering
  \includegraphics[width=\linewidth]{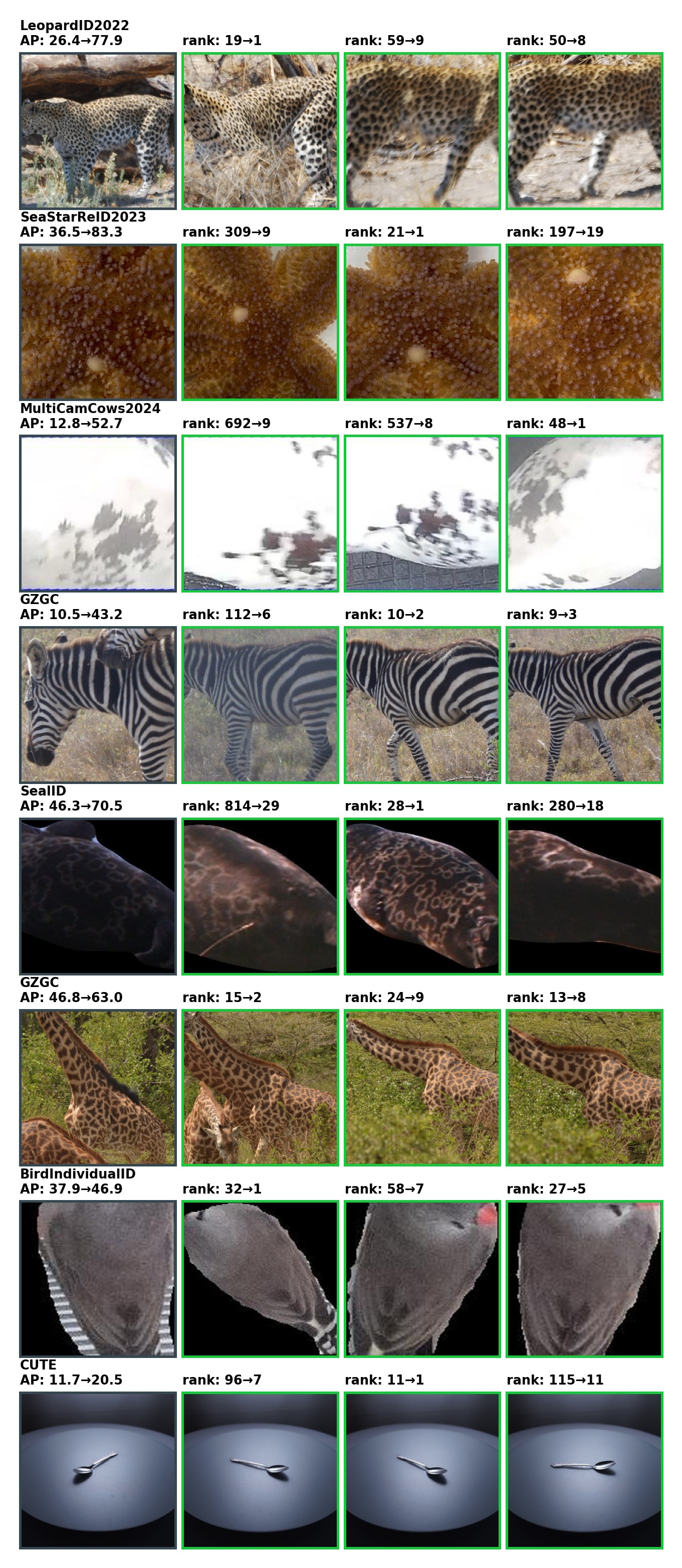}
  \caption{\textbf{Re-ranking with RRE.} The eight queries whose AP gains most from re-ranking.
  Left, the query and its AP before $\rightarrow$ after. Right, the correct photos that moved up
  the most, each labelled with its gallery rank before $\rightarrow$ after.}
  \label{fig:rre-biggest-wins}
\end{figure}

\Cref{fig:rre-biggest-wins} shows what those Overall gains look like on individual queries, for
DINOv3 ViT-L/16 + Circle Loss under the same selected configuration
$(k_1{=}7, k_2{=}2, \lambda{=}0.5, T{=}1)$. Every eligible query of four test galleries was scored
before and after re-ranking, $67{,}391$ in total, and the figure keeps the eight largest AP
increases. ShopID10K is held out of this figure and analysed on its own in Appendix~H. Each rank
is taken over the full category-agnostic gallery of that dataset with the query removed from its
own ranking, so a rank of $692$ means $691$ images the model preferred to a
correct match. Rows drawn from the pooled WildlifeReID-10k gallery are named by their source
collection, so SeaStarReID2023, MultiCamCows2024 and SealID are all WildlifeReID-10k test
categories. The recurring pattern is a correct photo that the base ranking buries in the hundreds
and that RRE lifts into the top ten, which is exactly the behaviour the reciprocal expansion is
meant to produce. A cow rises from rank $692$ to $9$, a seal from $814$ to $29$, a sea star from
$309$ to $9$.

\definecolor{overalllow}{RGB}{244,157,146}
\definecolor{overallhigh}{RGB}{126,205,137}

\begin{table*}[t]  %
\centering
\caption{\textbf{RRE re-ranking on fine-tuned checkpoints}, the best configuration of each backbone
family, under the category-agnostic pooled protocol. Within each block, best per column is in
\textbf{bold} and second-best is \underline{underlined}. Described in Sec.~F.}
\label{tab:rre-stage2}
\scriptsize
\setlength{\tabcolsep}{4pt}
\renewcommand{\arraystretch}{0.92}
\begin{tabular}{@{}l cccc *{10}{c}@{}}
\toprule
\multirow{2}{*}{Method} & \multirow{2}{*}{$k_1$} & \multirow{2}{*}{$k_2$} & \multirow{2}{*}{$\lambda$} & \multirow{2}{*}{$T$}
& \multicolumn{2}{c}{CUTE}
& \multicolumn{2}{c}{PetFace}
& \multicolumn{2}{c}{ShopID10K}
& \multicolumn{2}{c}{GZGC}
& \multicolumn{2}{c}{LeopardID2022} \\
\cmidrule(lr){6-7}\cmidrule(lr){8-9}\cmidrule(lr){10-11}\cmidrule(lr){12-13}\cmidrule(lr){14-15}
& & & & & mAP & Top-1 & mAP & Top-1 & mAP & Top-1 & mAP & Top-1 & mAP & Top-1 \\
\midrule
DINOv3 ViT-S/16 + Triplet ($m{=}0.4$)
& -- & -- & -- & -- & 47.3 & \textbf{88.6} & 44.9 & 39.8 & 31.6 & \textbf{46.6} & 28.7 & \textbf{57.2} & 14.2 & 71.0 \\
\quad + RRE (best)
& 5 & 3 & 0.7 & 1 & \underline{47.7} & 88.1 & \underline{45.1} & \underline{40.0} & \underline{33.8} & \textbf{46.6} & \textbf{30.5} & 56.2 & \underline{14.9} & \underline{71.1} \\
\quad + RRE (top-5)
& 10 & 2 & 0.7 & 1 & \textbf{47.9} & \underline{88.5} & \textbf{45.3} & \textbf{40.1} & \textbf{33.9} & \textbf{46.6} & \textbf{30.5} & 56.4 & \textbf{15.1} & 71.0 \\
\quad + RRE (top-10)
& 7 & 3 & 0.7 & 1 & \textbf{47.9} & 88.0 & \underline{45.1} & \underline{40.0} & \textbf{33.9} & \textbf{46.6} & \textbf{30.5} & 55.9 & \textbf{15.1} & \textbf{71.2} \\
\quad + RRE (top-20)
& 7 & 2 & 0.7 & 8 & 47.5 & 88.2 & 44.1 & 39.6 & 33.7 & \underline{46.4} & \underline{29.5} & \underline{56.5} & 14.7 & 70.5 \\
\midrule
DINOv3 ViT-B/16 + Circle ($m{=}0.4$, $\gamma{=}32$)
& -- & -- & -- & -- & 56.5 & \textbf{90.9} & 50.8 & 45.5 & 39.7 & \underline{53.9} & 27.9 & \underline{55.7} & 14.2 & \textbf{71.7} \\
\quad + RRE (best)
& 5 & 2 & 0.5 & 1 & \underline{56.9} & \textbf{90.9} & \underline{50.9} & \underline{45.7} & \underline{43.5} & \textbf{54.0} & \underline{30.0} & \textbf{55.8} & \underline{14.7} & 71.5 \\
\quad + RRE (top-5)
& 5 & 2 & 0.4 & 1 & \underline{56.9} & \underline{90.8} & 50.8 & 45.6 & \textbf{43.6} & \textbf{54.0} & \underline{30.0} & \textbf{55.8} & \underline{14.7} & 71.4 \\
\quad + RRE (top-10)
& 10 & 2 & 0.7 & 1 & \textbf{57.0} & 90.7 & \textbf{51.3} & \textbf{45.8} & 43.3 & \underline{53.9} & \textbf{30.2} & \underline{55.7} & \textbf{14.9} & \underline{71.6} \\
\quad + RRE (top-20)
& 7 & 3 & 0.7 & 7 & \underline{56.9} & 90.4 & 49.0 & 43.7 & 43.3 & 53.3 & 29.3 & 54.9 & \underline{14.7} & 70.6 \\
\midrule
DINOv3 ViT-L/16 + Circle ($m{=}0.4$, $\gamma{=}32$)
& -- & -- & -- & -- & 60.2 & \textbf{92.6} & \underline{55.4} & \underline{50.1} & 44.0 & \textbf{56.4} & 28.6 & \textbf{55.8} & 16.5 & \textbf{75.1} \\
\quad + RRE (best)
& 7 & 2 & 0.5 & 1 & \textbf{60.8} & \textbf{92.6} & \textbf{55.6} & \textbf{50.2} & 47.3 & \underline{56.3} & \textbf{30.2} & \underline{55.4} & \textbf{17.5} & \underline{75.0} \\
\quad + RRE (top-5)
& 5 & 2 & 0.4 & 1 & \underline{60.7} & \underline{92.5} & \textbf{55.6} & \underline{50.1} & \underline{47.5} & \textbf{56.4} & \textbf{30.2} & \underline{55.4} & \underline{17.2} & \underline{75.0} \\
\quad + RRE (top-10)
& 5 & 3 & 0.7 & 7 & 60.5 & 92.4 & 54.1 & 48.6 & \textbf{47.6} & \textbf{56.4} & \underline{29.6} & 55.0 & 17.0 & 74.4 \\
\quad + RRE (top-20)
& 7 & 3 & 0.6 & 6 & 60.6 & 91.9 & 52.1 & 46.5 & \underline{47.5} & 55.8 & 29.4 & 54.5 & 17.1 & 74.1 \\
\midrule
TIPSv2 L/14 + Circle ($m{=}0.4$, $\gamma{=}32$)
& -- & -- & -- & -- & 41.6 & \textbf{89.4} & \textbf{43.8} & \underline{38.1} & 41.5 & \underline{54.3} & 25.6 & \textbf{51.5} & 15.6 & \textbf{72.4} \\
\quad + RRE (best)
& 5 & 2 & 0.7 & 1 & \textbf{41.9} & \textbf{89.4} & \textbf{43.8} & \textbf{38.2} & \textbf{44.1} & 54.2 & \textbf{26.6} & 51.1 & \textbf{16.1} & 72.2 \\
\quad + RRE (top-5)
& 3 & 2 & 0.6 & 1 & \underline{41.7} & \underline{89.3} & \textbf{43.8} & \textbf{38.2} & \underline{44.0} & \textbf{54.4} & \underline{26.5} & \underline{51.2} & \underline{16.0} & \underline{72.3} \\
\quad + RRE (top-10)
& 3 & 2 & 0.4 & 1 & \underline{41.7} & \underline{89.3} & \underline{43.6} & \underline{38.1} & \underline{44.0} & \underline{54.3} & \underline{26.5} & \underline{51.2} & \underline{16.0} & \underline{72.3} \\
\quad + RRE (top-20)
& 3 & 3 & 0.7 & 5 & \underline{41.7} & 89.2 & 43.0 & 37.3 & \underline{44.0} & 54.1 & 26.4 & 50.6 & 15.9 & 71.6 \\
\midrule
\rowcolor{oursblue}
\textbf{Ours} (AnyReID)
& 7 & 2 & 0.5 & 1 & \textbf{60.8} & \textbf{92.6} & \textbf{55.6} & \textbf{50.2} & \textbf{47.3} & \textbf{56.3} & \textbf{30.2} & \textbf{55.4} & \textbf{17.5} & \textbf{75.0} \\
\midrule[\heavyrulewidth]
\multirow{2}{*}{Method} & & & &
& \multicolumn{2}{c}{Cow}
& \multicolumn{2}{c}{SealID}
& \multicolumn{2}{c}{PrimFace}
& \multicolumn{2}{c}{AAUZebraFish}
& \multicolumn{2}{c}{Overall} \\
\cmidrule(lr){6-7}\cmidrule(lr){8-9}\cmidrule(lr){10-11}\cmidrule(lr){12-13}\cmidrule(lr){14-15}
& & & & & mAP & Top-1 & mAP & Top-1 & mAP & Top-1 & mAP & Top-1 & mAP & Top-1 \\
\midrule
DINOv3 ViT-S/16 + Triplet ($m{=}0.4$)
&  &  &  &  & 36.4 & \underline{85.6} & 12.5 & 59.4 & 58.1 & 93.3 & 63.8 & \textbf{91.7} & \cellcolor{overalllow!43!white}37.5 & \cellcolor{overalllow!13!white}\textbf{70.4} \\
\quad + RRE (best)
&  &  &  &  & 38.3 & \textbf{86.1} & 14.0 & \textbf{61.3} & 61.0 & \textbf{93.5} & \underline{67.4} & 90.8 & \cellcolor{overalllow!9!white}39.2 & \cellcolor{overalllow!13!white}\textbf{70.4} \\
\quad + RRE (top-5)
&  &  &  &  & \textbf{39.1} & \underline{85.6} & \underline{14.3} & \underline{59.7} & \textbf{62.3} & \underline{93.4} & \textbf{68.6} & \underline{91.4} & \cellcolor{overallhigh!1!white}\textbf{39.7} & \cellcolor{overalllow!17!white}\underline{70.3} \\
\quad + RRE (top-10)
&  &  &  &  & \underline{38.9} & \textbf{86.1} & \textbf{14.5} & \textbf{61.3} & \underline{62.1} & \underline{93.4} & \textbf{68.6} & 91.1 & \cellcolor{overalllow!1!white}\underline{39.6} & \cellcolor{overalllow!13!white}\textbf{70.4} \\
\quad + RRE (top-20)
&  &  &  &  & 37.2 & 84.9 & 13.2 & 58.1 & 59.5 & 93.0 & 64.8 & \textbf{91.7} & \cellcolor{overalllow!29!white}38.2 & \cellcolor{overalllow!30!white}69.9 \\
\midrule
DINOv3 ViT-B/16 + Circle ($m{=}0.4$, $\gamma{=}32$)
&  &  &  &  & 33.8 & \textbf{82.5} & 12.7 & \underline{58.2} & 61.7 & \textbf{94.8} & 63.2 & 94.3 & \cellcolor{overallhigh!9!white}40.1 & \cellcolor{overallhigh!37!white}\underline{71.9} \\
\quad + RRE (best)
&  &  &  &  & \underline{35.2} & \textbf{82.5} & 13.8 & 58.1 & \underline{63.7} & \underline{94.6} & 65.6 & \underline{94.9} & \cellcolor{overallhigh!39!white}\underline{41.6} & \cellcolor{overallhigh!40!white}\textbf{72.0} \\
\quad + RRE (top-5)
&  &  &  &  & \underline{35.2} & \underline{82.4} & \underline{13.9} & 58.1 & \underline{63.7} & \underline{94.6} & \underline{65.7} & \underline{94.9} & \cellcolor{overallhigh!39!white}\underline{41.6} & \cellcolor{overallhigh!40!white}\textbf{72.0} \\
\quad + RRE (top-10)
&  &  &  &  & \textbf{36.1} & \textbf{82.5} & \textbf{14.3} & \underline{58.2} & \textbf{65.4} & \underline{94.6} & \textbf{67.2} & 94.6 & \cellcolor{overallhigh!52!white}\textbf{42.2} & \cellcolor{overallhigh!40!white}\textbf{72.0} \\
\quad + RRE (top-20)
&  &  &  &  & 34.9 & 82.2 & 13.7 & \textbf{59.7} & 63.5 & 94.1 & 64.3 & \textbf{95.2} & \cellcolor{overallhigh!29!white}41.1 & \cellcolor{overallhigh!27!white}71.6 \\
\midrule
DINOv3 ViT-L/16 + Circle ($m{=}0.4$, $\gamma{=}32$)
&  &  &  &  & 33.1 & \underline{81.3} & 13.7 & \underline{63.0} & 66.3 & \textbf{94.3} & 66.9 & \textbf{95.8} & \cellcolor{overallhigh!64!white}42.8 & \cellcolor{overallhigh!100!white}\textbf{73.8} \\
\quad + RRE (best)
&  &  &  &  & \textbf{34.9} & 81.2 & \textbf{15.8} & 62.8 & \textbf{68.8} & 93.8 & \textbf{70.3} & \underline{95.5} & \cellcolor{overallhigh!100!white}\textbf{44.6} & \cellcolor{overallhigh!93!white}\underline{73.6} \\
\quad + RRE (top-5)
&  &  &  &  & \underline{34.3} & 81.1 & 15.1 & 62.9 & \underline{67.9} & 93.8 & \underline{69.4} & \underline{95.5} & \cellcolor{overallhigh!92!white}\underline{44.2} & \cellcolor{overallhigh!93!white}\underline{73.6} \\
\quad + RRE (top-10)
&  &  &  &  & 33.8 & \textbf{81.5} & 14.8 & \textbf{63.7} & 67.2 & \underline{94.1} & 67.7 & 95.2 & \cellcolor{overallhigh!80!white}43.6 & \cellcolor{overallhigh!90!white}73.5 \\
\quad + RRE (top-20)
&  &  &  &  & 33.9 & 81.2 & \underline{15.2} & \underline{63.0} & 67.8 & 94.0 & 67.5 & 94.3 & \cellcolor{overallhigh!78!white}43.5 & \cellcolor{overallhigh!67!white}72.8 \\
\midrule
TIPSv2 L/14 + Circle ($m{=}0.4$, $\gamma{=}32$)
&  &  &  &  & 29.0 & \underline{76.9} & 10.3 & \underline{51.2} & 50.2 & \textbf{89.8} & 54.3 & \textbf{90.2} & \cellcolor{overalllow!100!white}34.7 & \cellcolor{overalllow!87!white}\textbf{68.2} \\
\quad + RRE (best)
&  &  &  &  & \textbf{29.8} & 76.7 & \textbf{11.1} & \textbf{51.3} & \textbf{52.7} & \underline{89.7} & \textbf{56.7} & \underline{89.9} & \cellcolor{overalllow!76!white}\textbf{35.9} & \cellcolor{overalllow!90!white}\underline{68.1} \\
\quad + RRE (top-5)
&  &  &  &  & \underline{29.4} & 76.8 & \underline{10.8} & \underline{51.2} & 51.6 & \textbf{89.8} & \underline{55.5} & \textbf{90.2} & \cellcolor{overalllow!84!white}\underline{35.5} & \cellcolor{overalllow!87!white}\textbf{68.2} \\
\quad + RRE (top-10)
&  &  &  &  & \underline{29.4} & 76.8 & \underline{10.8} & \underline{51.2} & \underline{51.7} & \textbf{89.8} & \underline{55.5} & \textbf{90.2} & \cellcolor{overalllow!84!white}\underline{35.5} & \cellcolor{overalllow!90!white}\underline{68.1} \\
\quad + RRE (top-20)
&  &  &  &  & 29.3 & \textbf{77.0} & 10.7 & 50.6 & 51.2 & \textbf{89.8} & 55.0 & 89.6 & \cellcolor{overalllow!90!white}35.2 & \cellcolor{overalllow!100!white}67.8 \\
\midrule
\rowcolor{oursblue}
\textbf{Ours} (AnyReID)
&  &  &  &  & \textbf{34.9} & \textbf{81.2} & \textbf{15.8} & \textbf{62.8} & \textbf{68.8} & \textbf{93.8} & \textbf{70.3} & \textbf{95.5} & \textbf{44.6} & \textbf{73.6} \\
\bottomrule
\end{tabular}
\end{table*}

\begin{table*}[h]  %
\centering
\caption{Fine-tuning and re-ranking ablation for the three backbones not shown in the main paper,
under the \emph{category-agnostic} protocol. Format identical to Table~\ref{tab:ablation-classdisjoint} of the main paper. Best per
column across the three backbone blocks in \textbf{bold}. The final \textbf{Ours} row repeats our
full pipeline, DINOv3 ViT-L/16 + Circle ($m{=}0.4$, $\gamma{=}32$) with RRE, for reference.}
\label{tab:ablation-extra}
\small
\setlength{\tabcolsep}{4pt}
\renewcommand{\arraystretch}{1.05}
\begin{tabular}{@{}l*{10}{c}@{}}
\toprule
\multirow{2}{*}{Method}
& \multicolumn{2}{c}{CUTE}
& \multicolumn{2}{c}{PetFace}
& \multicolumn{2}{c}{ShopID10K}
& \multicolumn{2}{c}{GZGC}
& \multicolumn{2}{c}{LeopardID2022} \\
\cmidrule(lr){2-3}\cmidrule(lr){4-5}\cmidrule(lr){6-7}\cmidrule(lr){8-9}\cmidrule(lr){10-11}
& mAP & Top-1 & mAP & Top-1 & mAP & Top-1 & mAP & Top-1 & mAP & Top-1 \\
\midrule
DINOv3 ViT-S/16
& 45.7 & 87.6 & 37.9 & 33.1 & 27.0 & 40.8 & 27.2 & 55.3 & 13.5 & 69.7 \\
\quad + Circle\dag
& 45.2 & 88.1 & 43.2 & 38.0 & 34.4 & 49.0 & 26.8 & 53.9 & 14.4 & 71.2 \\
\quad\quad + RRE
& -- & -- & -- & -- & -- & -- & -- & -- & -- & -- \\
\quad + Triplet\dag
& 47.3 & 88.6 & 44.9 & 39.8 & 31.6 & 46.6 & 28.7 & 57.2 & 14.2 & 71.0 \\
\quad\quad + RRE
& 47.7 & 88.1 & 45.1 & 40.0 & 33.8 & 46.6 & \textbf{30.5} & 56.2 & 14.9 & 71.1 \\
\midrule
DINOv3 ViT-B/16
& 60.4 & 90.9 & 41.1 & 36.0 & 27.3 & 40.7 & 27.3 & 54.8 & 14.5 & 71.6 \\
\quad + Circle\dag
& 56.5 & 90.9 & 50.8 & 45.5 & 39.7 & 53.9 & 27.9 & 55.7 & 14.2 & 71.7 \\
\quad\quad + RRE
& 56.9 & 90.9 & 50.9 & 45.7 & 43.5 & 54.0 & 30.0 & 55.8 & 14.7 & 71.5 \\
\quad + Triplet\dag
& \textbf{62.3} & 91.7 & \textbf{51.2} & \textbf{46.0} & 32.0 & 45.7 & 29.5 & \textbf{58.9} & 13.8 & 70.5 \\
\quad\quad + RRE
& -- & -- & -- & -- & -- & -- & -- & -- & -- & -- \\
\midrule
TIPSv2 L/14
& 53.4 & \textbf{93.3} & 28.2 & 23.7 & 38.4 & 50.8 & 21.1 & 43.8 & 15.8 & 70.9 \\
\quad + Circle\dag
& 41.6 & 89.4 & 43.8 & 38.1 & 41.5 & \textbf{54.3} & 25.6 & 51.5 & 15.6 & 72.4 \\
\quad\quad + RRE
& 41.9 & 89.4 & 43.8 & 38.2 & \textbf{44.1} & 54.2 & 26.6 & 51.1 & 16.1 & 72.2 \\
\quad + Triplet\dag
& 44.0 & 89.7 & 41.1 & 35.4 & 39.6 & 52.4 & 24.1 & 48.8 & \textbf{16.4} & \textbf{72.9} \\
\quad\quad + RRE
& -- & -- & -- & -- & -- & -- & -- & -- & -- & -- \\
\midrule
\rowcolor{oursblue}
\textbf{Ours} (AnyReID)
& \textbf{60.8} & \textbf{92.6} & \textbf{55.6} & \textbf{50.2} & \textbf{47.3} & \textbf{56.3} & \textbf{30.2} & \textbf{55.4} & \textbf{17.5} & \textbf{75.0} \\
\midrule[\heavyrulewidth]
Method
& \multicolumn{2}{c}{Cow}
& \multicolumn{2}{c}{SealID}
& \multicolumn{2}{c}{PrimFace}
& \multicolumn{2}{c}{AAUZebraFish}
& \multicolumn{2}{c}{Overall} \\
\cmidrule(lr){2-3}\cmidrule(lr){4-5}\cmidrule(lr){6-7}\cmidrule(lr){8-9}\cmidrule(lr){10-11}
& mAP & Top-1 & mAP & Top-1 & mAP & Top-1 & mAP & Top-1 & mAP & Top-1 \\
\midrule
DINOv3 ViT-S/16
& 34.1 & 84.6 & 10.2 & 51.7 & 48.3 & 90.6 & 54.2 & 92.3 & \cellcolor{overalllow!48!white}33.1 & \cellcolor{overalllow!9!white}67.3 \\
\quad + Circle\dag
& 34.3 & 83.9 & 12.1 & 58.3 & 57.4 & 92.7 & 62.0 & 90.8 & \cellcolor{overallhigh!13!white}36.6 & \cellcolor{overallhigh!44!white}69.6 \\
\quad\quad + RRE
& -- & -- & -- & -- & -- & -- & -- & -- & -- & -- \\
\quad + Triplet\dag
& 36.4 & 85.6 & 12.5 & 59.4 & 58.1 & 93.3 & 63.8 & 91.7 & \cellcolor{overallhigh!29!white}37.5 & \cellcolor{overallhigh!63!white}70.4 \\
\quad\quad + RRE
& \textbf{38.3} & \textbf{86.1} & \textbf{14.0} & \textbf{61.3} & 61.0 & 93.5 & \textbf{67.4} & 90.8 & \cellcolor{overallhigh!58!white}39.2 & \cellcolor{overallhigh!63!white}70.4 \\
\midrule
DINOv3 ViT-B/16
& 30.8 & 81.4 & 9.6 & 46.1 & 56.0 & 92.8 & 59.8 & 91.1 & \cellcolor{overallhigh!8!white}36.3 & \cellcolor{overalllow!9!white}67.3 \\
\quad + Circle\dag
& 33.8 & 82.5 & 12.7 & 58.2 & 61.7 & \textbf{94.8} & 63.2 & 94.3 & \cellcolor{overallhigh!74!white}40.1 & \cellcolor{overallhigh!98!white}71.9 \\
\quad\quad + RRE
& 35.2 & 82.5 & 13.8 & 58.1 & \textbf{63.7} & 94.6 & 65.6 & \textbf{94.9} & \cellcolor{overallhigh!100!white}\textbf{41.6} & \cellcolor{overallhigh!100!white}\textbf{72.0} \\
\quad + Triplet\dag
& 33.9 & 83.6 & 10.8 & 54.0 & 61.8 & 94.7 & 62.6 & 93.8 & \cellcolor{overallhigh!69!white}39.8 & \cellcolor{overallhigh!77!white}71.0 \\
\quad\quad + RRE
& -- & -- & -- & -- & -- & -- & -- & -- & -- & -- \\
\midrule
TIPSv2 L/14
& 23.3 & 72.2 & 8.8 & 45.6 & 34.5 & 82.6 & 47.0 & 87.8 & \cellcolor{overalllow!100!white}30.1 & \cellcolor{overalllow!100!white}63.4 \\
\quad + Circle\dag
& 29.0 & 76.9 & 10.3 & 51.2 & 50.2 & 89.8 & 54.3 & 90.2 & \cellcolor{overalllow!20!white}34.7 & \cellcolor{overallhigh!12!white}68.2 \\
\quad\quad + RRE
& 29.8 & 76.7 & 11.1 & 51.3 & 52.7 & 89.7 & 56.7 & 89.9 & \cellcolor{overallhigh!1!white}35.9 & \cellcolor{overallhigh!9!white}68.1 \\
\quad + Triplet\dag
& 25.0 & 73.3 & 9.1 & 47.9 & 47.5 & 90.0 & 54.6 & 90.8 & \cellcolor{overalllow!41!white}33.5 & \cellcolor{overalllow!21!white}66.8 \\
\quad\quad + RRE
& -- & -- & -- & -- & -- & -- & -- & -- & -- & -- \\
\midrule
\rowcolor{oursblue}
\textbf{Ours} (AnyReID)
& \textbf{34.9} & \textbf{81.2} & \textbf{15.8} & \textbf{62.8} & \textbf{68.8} & \textbf{93.8} & \textbf{70.3} & \textbf{95.5} & \textbf{44.6} & \textbf{73.6} \\
\bottomrule
\end{tabular}

\end{table*}

\section*{H\quad Everyday Objects: Retrieval for Robotics}
\label{suppl:everyday}

\begin{figure}[!t]
  \centering
  \includegraphics[width=\linewidth]{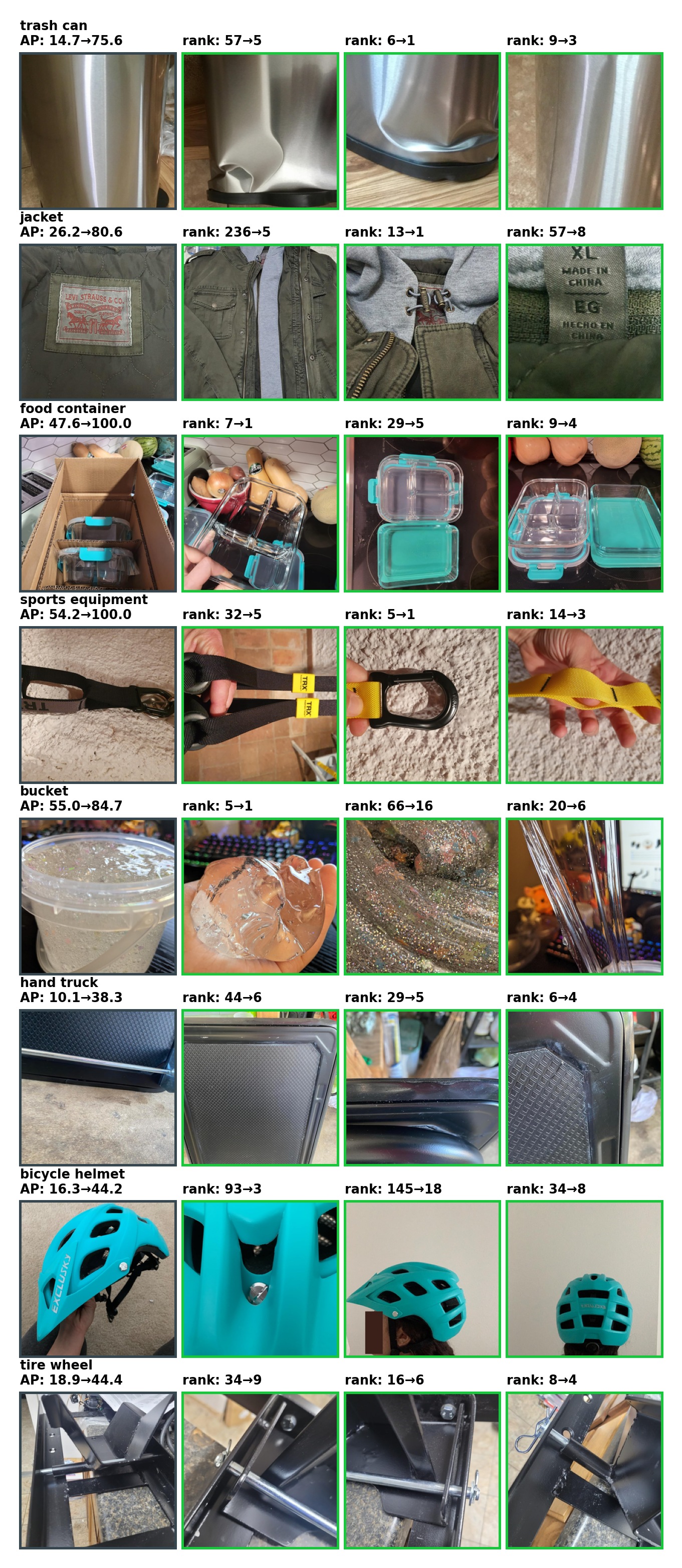}
  \caption{\textbf{Re-ranking on everyday objects.} The ShopID10K queries whose AP gains most
  from re-ranking, one row per object category. Layout as in \Cref{fig:rre-biggest-wins}.}
  \label{fig:rre-shopid}
\end{figure}

\Cref{fig:rre-shopid} repeats the analysis on ShopID10K alone, one row per object category. We
single this dataset out because it is the benchmark's closest proxy to what an embodied agent
actually sees. The photographs are taken by owners rather than by a capture rig, the viewpoint and
the distance change between shots of the same object, the object is often partly occluded or lost
in clutter, and at query time no category label is available, which is precisely the
category-agnostic setting a robot faces when it has to decide whether the mug on this table is the
mug it saw in another room.

What makes the method a plausible fit for that application is its cost. The backbone stays frozen
and the only trained weights are a LoRA adapter of rank $16$ on the query and value projections,
trained once on the class-disjoint training split and never again. Enrolling a new object needs no
gradient step at all, only its photograph added to the gallery, so the per-object cost is one
forward pass. RRE adds no learned parameters whatsoever and runs on the embeddings the retrieval
system already stores. Embedding is cheap enough to matter in practice, $404$\,s for the
$105{,}975$ test images on a single GPU as reported in \Cref{tab:all-scales-pooled}.

Quality follows the same order as everywhere else in this paper, and on this dataset the margins
are large. Frozen DINOv3 ViT-L/16 reaches $27.3$ mAP on ShopID10K, fine-tuning with Circle Loss
takes it to $44.0$, and re-ranking adds a further $3.3$ to $47.3$. The rows of
\Cref{fig:rre-shopid} show where that last step comes from. A jacket recognised from its inner
label, a trash can from a fragment of its lid, a food container photographed inside its shipping
box, all of them retrieved from an unlabelled gallery of $14{,}321$ images of other people's
belongings.

\section*{I\quad Ablation: Additional Backbones}
\label{suppl:ablation-extra}

Table~\ref{tab:ablation-extra} extends the ablation study of Table~\ref{tab:ablation-classdisjoint} in the main paper to the
three backbones it leaves out, DINOv3 ViT-S/16, DINOv3 ViT-B/16 and TIPSv2 L/14. The evaluation
protocol is the same category-agnostic one: each backbone is assessed frozen, then fine-tuned with
Circle or Triplet Loss (\dag), then with RRE re-ranking on top.
The trends match the main paper. Fine-tuning gives the largest gain, worth $3.4$ to $4.6$ mAP
Overall on every backbone, and it helps most on ShopID10K and on the wildlife categories. RRE then
adds a further $1.5$ to $1.7$ mAP Overall wherever it was run. Scale still does not decide the
outcome. Fine-tuned DINOv3-B reaches $41.6$ mAP Overall against $39.2$ for DINOv3-S and $35.9$ for
TIPSv2 L/14, and on Cow the small backbone stays ahead of both larger ones.

\end{document}